\documentclass[10pt,twocolumn,letterpaper]{article}

\PassOptionsToPackage{table}{xcolor}

\usepackage[pagenumbers]{cvpr} % arXiv version (camera-ready style + page numbers)

\renewcommand{\paragraph}[1]{\smallskip\noindent\textbf{#1}}

\usepackage{enumitem}
\usepackage{graphicx}
\usepackage{amsmath,amssymb}
\usepackage{booktabs}
\usepackage{multirow}
\usepackage{array}
\usepackage{adjustbox}
\usepackage{cuted}
\usepackage{xspace}
\usepackage{pifont}
\usepackage{float}
\usepackage{placeins}
\usepackage{threeparttable}
\usepackage{xurl}
\definecolor{ForestGreen}{RGB}{34,139,34}
\definecolor{MapGreen}{RGB}{34,139,34}
\definecolor{GapGray}{RGB}{150,150,150}
\definecolor{RowBlue}{RGB}{240,246,253}
\newcolumntype{C}{>{\centering\arraybackslash}p{1.85cm}}
\usepackage[numbers,sort&compress]{natbib}
\usepackage[pagebackref,breaklinks,colorlinks,allcolors=cvprblue]{hyperref}
\usepackage[capitalize]{cleveref}
\crefname{appendix}{App.}{Apps.}
\Crefname{appendix}{App.}{Apps.}
\crefname{subappendix}{App.}{Apps.}
\Crefname{subappendix}{App.}{Apps.}
\crefname{subsubappendix}{App.}{Apps.}
\Crefname{subsubappendix}{App.}{Apps.}

\newcommand{\bench}{MEANDER\xspace}
\newcommand{\ours}{MEANDER}
\newcommand{\cmark}{\ding{51}}
\newcommand{\xmark}{\ding{55}}
\newcommand{\benchsyn}{MEANDER-syn\xspace}

\newcommand{\benchreal}{MEANDER-real\xspace}
\newcommand{\method}{MapMaker\xspace}

\newif\ifshowtodos \showtodosfalse

\newcommand{\VV}{V$\rightarrow$V\xspace}
\newcommand{\VT}{V$\rightarrow$T\xspace}
\newcommand{\TV}{T$\rightarrow$V\xspace}

\newif\ifdrafting
\draftingfalse % To hide comments
\ifdrafting
   
    \newcommand{\ds}[1]{\textcolor{red}{[Deqing: #1]}}
    \newcommand{\raphi}[1]{\textcolor{blue}{[Raphi: #1]}}
    \newcommand{\leo}[1]{\textcolor{purple}{[Leo: #1]}}
\else
   
    \newcommand{\ds}[1]{}
    \newcommand{\raphi}[1]{}
    \newcommand{\leo}[1]{}
    
\fi

\definecolor{cvprblue}{rgb}{0.21,0.49,0.74}
\usepackage[pagebackref,breaklinks,colorlinks,allcolors=cvprblue]{hyperref}

\def\confName{CVPR}
\def\confYear{2027}

\title{\bench: Diagnosing and Bridging the Motion-Geometry Gap \\ in Vision-Language Models}

\author{
Raphi Kang\textsuperscript{\dag\ddag*} \quad
Junhwa Hur\textsuperscript{\dag} \quad
Maks Ovsjanikov\textsuperscript{\dag} \quad
Pietro Perona\textsuperscript{\ddag} \\
Deqing Sun\textsuperscript{\dag} \quad
Leonidas Guibas\textsuperscript{\dag} \quad
Ming-Hsuan Yang\textsuperscript{\dag} \\[0.6em]
{\normalsize \textsuperscript{\dag}Google DeepMind \qquad \textsuperscript{\ddag}California Institute of Technology}
}

\begin{document}

\maketitle
{\renewcommand{\thefootnote}{*}%
 \footnotetext{Work performed while the author was at Google DeepMind.}}

\begin{strip}
  \centering
  \captionsetup{hypcap=false}
  \includegraphics[width=\textwidth]{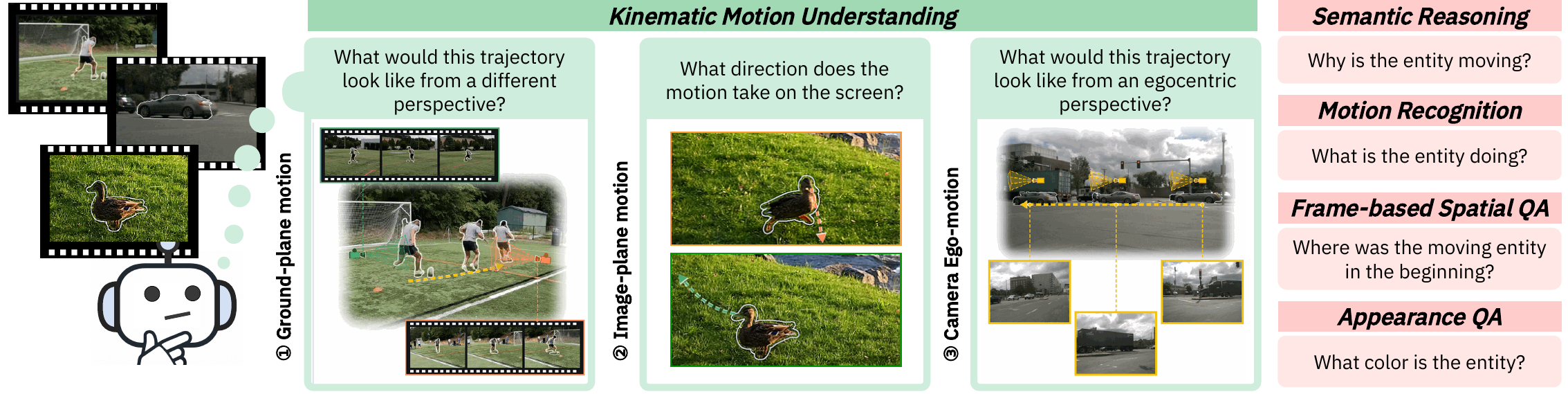}
  \vspace{-15pt}
  \captionof{figure}{\textbf{3D motion understanding is multi-faceted.} A VLM that understands kinematic motion
  should be able to infer how a trajectory looks from another perspective
  (ground-plane motion), how it moves on screen (image-plane motion),
  and what the moving camera sees (camera ego-motion). Unlike the tasks on the right, these require reasoning about how things move.}
  \label{fig:teaser}
\end{strip}

\begin{abstract}
Can vision-language models (VLMs) reason about 3D motion trajectories across viewpoints, or do they mainly rely on 2D image-plane cues and appearance shortcuts? To investigate this motion-geometry gap, we introduce \bench (\textbf{M}otion \textbf{E}quivalence under
\textbf{A}ppearance, \textbf{N}ovel-view, \textbf{D}omain, \textbf{E}go/exo,
and \textbf{R}endering shifts), a scalable pipeline rendering
human trajectories from synchronized third-person, egocentric, and moving
cameras across distinct environments.
We construct  \textbf{\bench-bench} (12K QA pairs across synthetic videos and real Ego-Exo4D videos) and \textbf{\bench-data} (120K labeled videos).
Evaluating 19 open-source and proprietary VLMs reveals a stark divide: frontier models handle appearance shifts ($>$97\% accuracy) yet drop sharply under camera and ego-exo viewpoint changes, while open models (4B-30B) fall to or below chance, and all models favor screen-space over egocentric descriptions.
To bridge this motion-geometry understanding gap, we propose \method, a modular front-end combining geometric vision tools and two lightweight probes to reconstruct ground-plane, image-plane, or camera ego-motion as structured text maps.
Plugged zero-shot into nine frozen VLMs, \method significantly improves average accuracy by 6.8p on MEANDER and 5.8p across six external motion, navigation, and driving benchmarks. LoRA finetuning further raises MEANDER accuracy by 6.8-12.7 points over zero-shot maps. Released data and weights will be shared at the project page: \hyperlink{{}https://raphoo.github.io/MEANDER/}{{}https://raphoo.github.io/MEANDER/}
\vspace{-10pt}

\end{abstract}

\begin{figure*}[t]
  \centering
  \includegraphics[width=\textwidth]{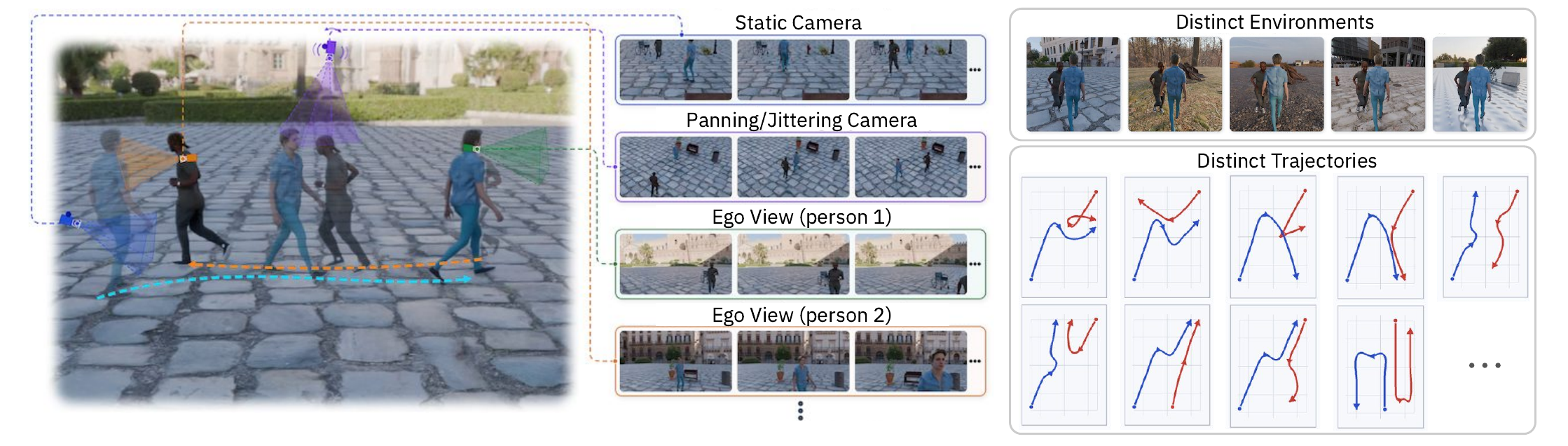}
  \vspace{-22pt}
  \caption{\textbf{\bench renders the same trajectories} from many
  synchronized cameras (static, panning/jittering, and each actor's
  egocentric view) across geometrically and kinematically diverse paths in distinct environments, for evaluation suites or
  training data.}
  \label{fig:meander}
  \vspace{-1em}
\end{figure*}

\section{Introduction}
\label{sec:intro}

Understanding how entities move through 3D space is foundational to visual intelligence. From infancy, humans individuate objects through motion~\cite{kellman1983perception,spelke1990principles} and imitate actions across viewpoints by mapping exocentric observations into their own egocentric reference frame~\cite{heyes2001causes, meltzoff1988deferred, piaget1956child,flavell1981young}.
With this geometric understanding, we know that several viewpoints can observe the same motion trajectory and see very different things. A car that goes from \textit{right to left} from the view of a pedestrian on one corner of the street appears to go \textit{left to right} for a pedestrian standing opposite, while the driver just sees themselves move forward in a \textit{straight line}. 
This can take place in many distinct environments with moving entities of distinct appearances, and as long as the actual kinematic displacements of the entities are equivalent we would know the two trajectories are equal.

Vision-language models (VLMs), by contrast, might appear to understand motion, while instead relying on spurious appearance and semantic shortcuts~\cite{ribeiro2016should,zech2018variable, lee2026waydidmovediagnosing}. For instance, a model may infer that a car turned left from an active blinker or road layout in a single frame rather than tracking its displacement over time. Existing benchmarks rarely expose this failure mode: most evaluate action semantics or temporal perception from a single viewpoint without controlling scene appearance~\cite{hong2025motionbench,liu2024tempcompass,shangguan2025tomato}, or test semantic alignment between egocentric and exocentric clips rather than trajectory equivalence~\cite{he2025egoexobench}. Consequently, they leave open a fundamental \emph{motion-geometry gap} - the divide between perceiving 2D screen-space cues and reasoning over 3D perspective-invariant trajectories.

\begin{table*}[t]
\centering
\caption{\textbf{Comparison of \ours{} with existing temporal, motion, and spatial video benchmarks.} \ours{} is the only benchmark that combines 3D ground truth, egocentric views, and controlled appearance changes, with motion QA in distinct reference frames.}
\vspace{-5pt}
\label{tab:benchmark_comparison}
\resizebox{\textwidth}{!}{%
\begin{tabular}{l ccccc c ccccc}
\toprule
 & \multicolumn{6}{c}{\textbf{Video Properties}} & \multicolumn{5}{c}{\textbf{VQA \& Task Design}} \\
\cmidrule(lr){2-7} \cmidrule(lr){8-12}
\textbf{Benchmark} & \textbf{GT 3D} & \textbf{Ego View} & \textbf{Repeated Motion} & \textbf{\# Cams /} & \textbf{\# Total} & \textbf{Avg. Length} & \textbf{Entity} & \textbf{QA} & \textbf{Max Videos} & \textbf{Reference Frame} & \textbf{\# Total} \\
 & \textbf{Avail.} & \textbf{Avail.} & \textbf{(Diff. Appear.)} & \textbf{Scene} & \textbf{Videos} & \textbf{(sec)} & \textbf{Motion QA} & \textbf{Scope} & \textbf{in Context} & \textbf{Descriptions} & \textbf{Samples} \\
\midrule
TOMATO~\cite{shangguan2025tomato} & \xmark & \xmark & \xmark & 1 & 1,417 & 9.2s & \cmark & Full video & 1 & Cam & 1,484 \\
\rowcolor{RowBlue}TempCompass~\cite{liu2024tempcompass} & \xmark & \xmark & \xmark & 1 & 410 & 11.4s & \cmark & Mixed & 1 & Cam & 7,540 \\
MotionBench~\cite{hong2025motionbench} & Partial & \xmark & \xmark & 1 & 5,385 & $<$10s & \cmark & Mixed & 1 & Cam & 8,052 \\
\rowcolor{RowBlue}VSI-Bench~\cite{yang2025thinking} & \cmark & \cmark & \xmark & 1 & 288 & $\sim$120s & \xmark & Full video & 1 & Ego, Allo & 5,130 \\
EgoExoBench~\cite{he2025egoexobench} & \xmark & \cmark & \xmark & 2-5+ & 29,083 & 13.7s & \xmark & Action rec. & 5 & Ego, Cam & 7,330 \\
\rowcolor{RowBlue}CameraBench~\cite{lin2025camerabench} & \xmark & Partial & \xmark & 1 & 3,381 & 5.7s & \xmark & Full video & 1 & Cam & $\sim$10,000 \\
STSBench~\cite{fruhwirth2025stsbench} & \cmark & \cmark & \xmark & 6 & 150 scenes & $\leq$20s & \cmark & Full video & 6 & Ego & 971 \\
\rowcolor{RowBlue}EgoDyn-Bench~\cite{schaefer2026egodyn} & \cmark & \cmark & \xmark & 1 & 1,000 & 3.0s & \xmark & Full video & 1 & Ego & 14,000 \\
\midrule
\rowcolor{RowBlue}\textbf{MEANDER-bench (Ours)} & \cmark & \cmark & \cmark & 5-7 & 6,155 & 5.0s & \cmark & Full video & 5 & \textbf{ALL (Cam, Exo, Ego)} & 11,998 \\
\midrule
\textbf{MEANDER-data (Ours)} & \cmark & \cmark & \cmark & 1-20 & 119,864 & 3-10s & \cmark & Full video & 5 & \textbf{ALL (Cam, Exo, Ego)} & 89,763 \\
\bottomrule
\end{tabular}%
}
\end{table*}

In this work, we thus ask: \emph{Can VLMs track continuous trajectories across full clips and transform motion across observer reference frames, independent of appearance?} As illustrated in~\cref{fig:teaser}, genuine kinematic motion understanding spans three coupled facets: (1) an entity's \emph{ground-plane motion} in world or body-centric coordinates, which is invariant to camera viewpoint, (2) its \emph{image-plane motion} projected onto a specific observer's screen, and (3) the \emph{ego-motion} of a moving camera itself. Mastering these facets is essential for embodied applications ranging from indoor navigation, where robots interpret self-motion through cluttered scenes~\cite{lin2025camerabench,yang2025thinking}, to autonomous driving, where planners jointly reason about ego-motion and surrounding agents~\cite{fruhwirth2025stsbench,schaefer2026egodyn}.

To study these capabilities in a controlled setting, we introduce \textbf{MEANDER} (\cref{fig:meander}), a pipeline that renders identical 3D trajectories from synchronized static, moving, and egocentric cameras while varying one factor at a time (appearance, viewpoint, ego/exo perspective, background dynamics, speed, and camera artifacts). Paired with real multi-view clips from Ego-Exo4D~\cite{grauman2024egoexo4d}, we build \textbf{MEANDER-bench} (12K QA pairs) and \textbf{MEANDER-data} (120K labeled videos). MEANDER-bench uses appearance-trap distractors across three formats: video-to-video (\VV) matching tests visual invariance directly, while video-to-text (\VT) and text-to-video (\TV) tasks in camera-, world-, and body-centric frames disentangle visual perception from linguistic grounding.

Evaluation on \bench reveals a lack of motion understanding beyond the image plane in SoTA VLMs.  We probe whether model failures stem from poor visual representations in open-source VLMs, and find that 3D ground-plane motion information is difficult to recover from these representations. To address this shortcoming in perspective-invariant motion understanding,
we introduce \method (\cref{fig:mapmaker}),
which uses off-the-shelf vision tools to build a mental image of the motion
in the moving entity's ground-plane path in
their own frame, their image-plane path, or the camera's ego-motion.
Supplying the downstream VLM with these maps increases the zero-shot performance of a variety of models on \bench, as well as other open-source motion related benchmarks, by 6.8 and 5.8 percentage points on average, respectively. Further finetuning the model to maximally take advantage of such maps increases accuracy on \bench by a further 6.8-12.7 percentage points. The main contributions of this work are:
\begin{enumerate}[noitemsep]
  \item \textbf{The \bench Pipeline.} 
  A controllable multi-view and ego-exo generation pipeline yielding \textbf{\bench-bench} and \textbf{\bench-data}, to ask whether VLMs can understand motion beyond appearance and semantics.
  \item \textbf{Broad Model Evaluation.} 
  Evaluating 19 VLMs shows that they handle appearance better than viewpoint changes, and camera-centric descriptions better than egocentric ones.
  \item \textbf{Mental Imagery Approach.} We propose \textbf{\method}, a modular front-end that reconstructs motion using geometric vision tools and
  lightweight learned probes for zero-shot integration with weak VLMs.
  \item \textbf{Experimental Evaluation.} 
  \method shows consistent gains across nine VLMs on \bench, general motion, navigation, and driving benchmarks via zero-shot and LoRA finetuning.
\end{enumerate}

\section{Related Work}
\label{sec:related}

\paragraph{Video-QA benchmarking of VLMs.} Parts of TOMATO
\cite{shangguan2025tomato}, MotionBench \cite{hong2025motionbench}, and
TempCompass \cite{liu2024tempcompass} evaluate fine-grained motion and
temporal perception, and MotionAtlas \cite{motionatlas2026} evaluates
region-level motion captioning. These benchmarks use a single viewpoint per
question and do not control appearance or camera, so they cannot tell
whether a model understands motion or relies on semantics. To rule out such degenerate solutions, \bench holds the trajectory fixed and
varies exactly one factor at a time.

Synthetic human datasets
render people from multiple or moving cameras, but target pose and shape
estimation (BEDLAM2.0 \cite{tesch2025bedlam2}), action recognition from
unseen viewpoints (SURREACT \cite{varol2021surreact}), or egocentric
perception (EgoGen \cite{li2024egogen}). Simulated spatial-QA pipelines
generate question-answer pairs for VLMs at scale (SAT \cite{ray2024sat},
SIMS-V \cite{brown2025simsv}, VSI-Bench \cite{yang2025thinking}), but contain no dynamic moving entities.
\bench couples procedurally generated human trajectories with multi-view
and ego-exo rendering to produce questions specifically about cross-view
motion.

EgoExoBench \cite{he2025egoexobench} pairs ego and exo views but mostly
tests semantic and temporal association rather than motion. CameraBench
\cite{lin2025camerabench} probes camera motion, and STSBench
\cite{fruhwirth2025stsbench} and EgoDyn-Bench \cite{schaefer2026egodyn}
require perspective taking from a driver's point of view, coming closer to
translating ego-motion into an external view. Dynamic spatial benchmarks such as STI-Bench \cite{li2025stibench} or DSI-Bench
\cite{zhang2025dsibench} 
also separate observer from object motion, but none renders
the same motion from multiple synchronized viewpoints. \bench-bench isolates viewpoint invariance from appearance by rendering distinct
trajectories, including from each actor's point of view, in the same
environment.

\paragraph{Grounding VLMs in geometry and motion.}
Prior work has attempted to inject geometric priors via camera tokens or pose heads (Cambrian-P~\cite{yang2026cambrian}), Motion Chain-of-Thought (Motion-o~\cite{galoaa2026motiono}), or 3D scene abstraction with vision tools for static images (Abstract Perspective Change
\cite{lee2025perspective}).
In video VLMs, VLM-3R \cite{fan2025vlm3r} fuses 3D reconstruction tokens into the VLM, SpaceR \cite{ouyang2025spacer} trains map-based spatial reasoning via RL, and Map2Thought \cite{gao2026map2thought} constructs explicit metric
cognitive maps and reasons
over them step by step.
These methods target the layout of mostly static
scenes, whereas \method builds maps of how subjects and cameras move in dynamic scenes.

\section{\bench Benchmark}
\label{sec:bench}

\begin{figure*}[t]
  \centering
  \includegraphics[width=\textwidth]{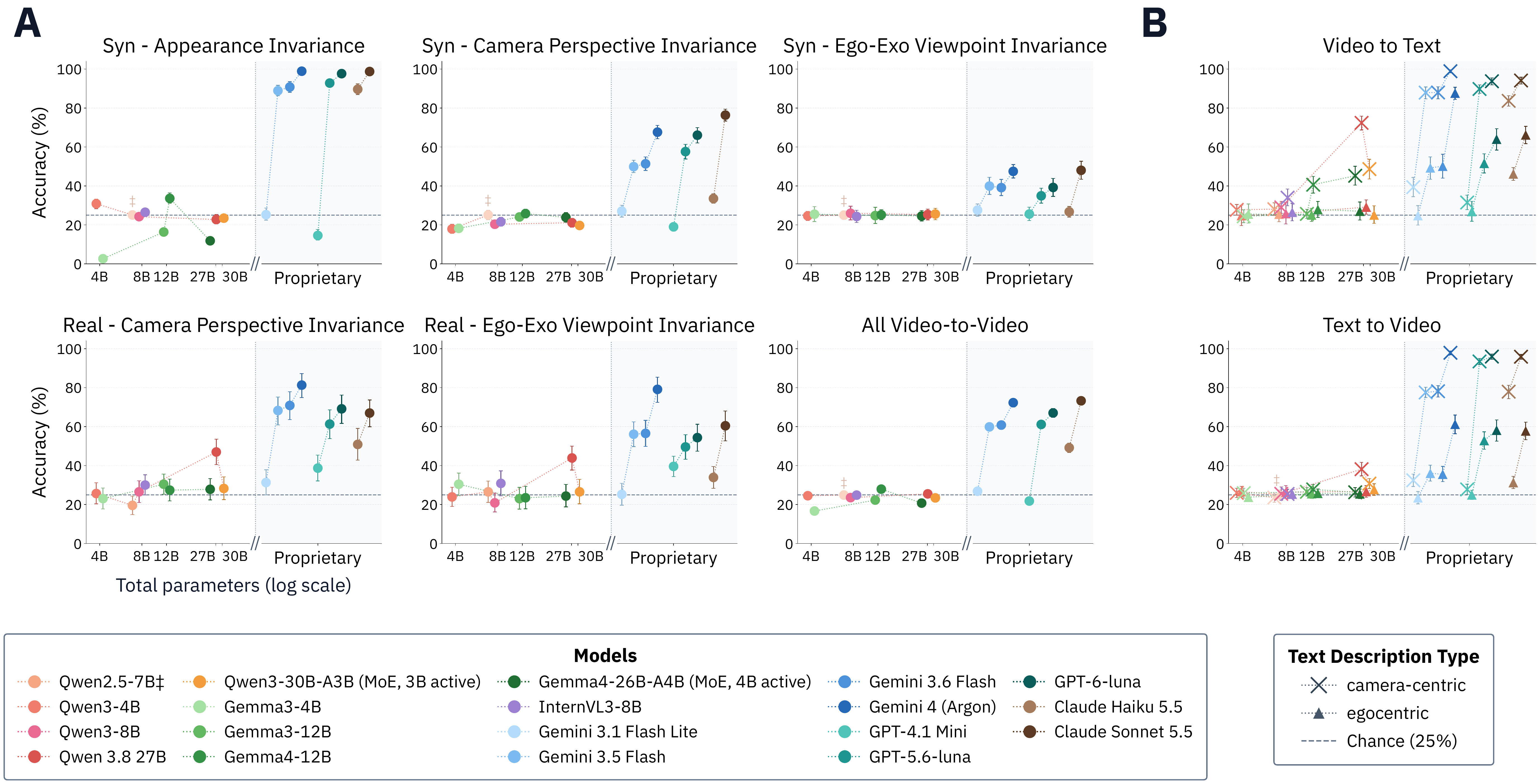}
  \vspace{-1.5em}
\caption{\textbf{\bench evaluation across 19 VLMs} (bars are 95\% intervals). Open models by parameter count;
  proprietary models from Google, OpenAI, and Anthropic. \textbf{A}: \VV. \textbf{B}: \VT and \TV
  with camera-based ($\times$) and egocentric ($\blacktriangle$)
  descriptions. (\ddag: degerenerate)}
  \vspace{-1em}
  \label{fig:t1}
\end{figure*}

We introduce \bench, which is a pipeline for controlled motion video generation.
Unlike existing video-QA suites which evaluate single-view 2D motion, static 3D scans, action
recognition, or semantic ego-exo alignment, \bench provides controlled 3D
trajectories across appearance shifts, multi-camera viewpoints, and
synchronized ego-exo perspectives (\cref{tab:benchmark_comparison}). \bench-bench questions ask how entities move
rather than what they are doing, and require reasoning over the full video
rather than recognizing an action from a few frames. For every video, we also provide descriptions from three distinct spatial reference frames:
camera-centric, exocentric (world-centric), and egocentric (body-centric).

\subsection{Data and task design}
\label{sec:tasks}

Here we describe the construction of \bench-bench. 
Every video-QA item is a multiple-choice
question with four options (chance $=25\%$) in one of three formats. The \VV, \VT and \TV formats test that skill purely visually, from video to language and from language to video, so failures of perception can be separated from failures of grounding motion in words. 

\paragraph{Video-to-video (\VV).} Given a query video, the model selects the
candidate video depicting the same trajectory. Hard distractors are
\emph{same-scene, same-actor} negatives that differ only in trajectory or video time window, while weak distractors depict different trajectories in different environments or camera viewpoints. Each split holds one factor fixed and changes another
between the query and the correct candidate:
\begin{itemize}\setlength{\itemsep}{1pt}
  \item \emph{Appearance (App)}: the camera is held constant, only the
  environment changes.
  \item \emph{Camera (Cam)}: the environment is held constant, only the
  camera viewpoint changes.
  \item \emph{Ego-exo (E-E)}: the environment is held constant, the reference video
  is filmed by an external camera, while the candidate options are egocentric.
\end{itemize}
The benchmark is designed to penalize reliance on appearance. In
appearance items, some distractors show a different motion in the query's
own environment, and in camera items, distractors are
filmed from the query's same camera. 

\paragraph{Video-to-text (\VT) and text-to-video (\TV).} The model matches a
video to a trajectory description, or vice versa. Descriptions use one of
three reference frames:
\emph{egocentric} (from A's own perspective: ``A turns left''),
\emph{exocentric} (in objective coordinates or cardinal directions), and
\emph{camera-based} (relative to the camera or screen).

\subsection{Synthetic video generation}
\label{sec:syn}

Our synthetic suite renders parametrically defined actor trajectories
$\mathcal{M}=\{\mathbf{x}_t\}_{t=1}^{T}$ on a ground plane with exact 3D
ground truth in Blender \cite{blender} using CMU Mocap \cite{cmu_mocap}. Each trajectory is re-rendered from
many synchronized cameras (static, panning or jittering, zooming, drone,
following, and the egocentric view of every actor) and in distinct
environments, keeping motion and timestamps identical (\cref{fig:meander}).
The benchmark contains 100 distinct two-person trajectories across five
environments, rendered from seven cameras per scene (five fixed exocentric
views and the egocentric view of each of two actors), for 4,606 unique
videos. The trajectories are kinematically diverse: actor speeds span
0.21-2.44\,m/s and path lengths 1.07-12.20\,m (both over $11\times$),
across 15 geometric families (\cref{app:diversity}). Although our pipeline renders about 100 distinct avatars for \bench-data, the
benchmark uses the same two, because some appearances are easier to find
and describe than others (\eg, a person in red \vs one in camouflage in a
forest), and we do not want appearance to confound motion. 

\paragraph{Adding clutter and camera artifacts.} To test robustness to small
visual changes, we render five clutter variants: \emph{Clean} (only the
actors), \emph{A} (up to five moving objects, such as rolling balls and a
wheelchair), \emph{B} (up to three stationary background people), \emph{C}
(up to three pedestrians walking along the scene's edges), and \emph{D}
(up to six background people, three stationary and three walking).
\bench-bench includes all five; \bench-data uses only \emph{Clean} and
\emph{D}, the two extremes. We also render retimed playback
($0.5\times$-$1.5\times$) and cameras that jitter, pan, or zoom, which change
the image but not the world (\cref{app:clutter}).

\paragraph{Incorporating real videos.} To ascertain our findings are not just artifacts of the synthetic generation process, we source 
multi-view synchronized ego and exo clips from Ego-Exo4D
\cite{grauman2024egoexo4d} and follow the same \VV protocol as with the synthetic videos,
with 460 camera and ego-exo items across 90 takes. These real video counterparts are only an
approximation of the synthetic benchmark. In reality, one cannot perform
exactly the same motion in distinct settings multiple times, or wear
exactly the same clothes while being filmed in the same environment from
different cameras. We therefore omit an appearance split and \VT and \TV
items for the real counterpart of \bench-bench, and replace camera and ego-exo items whose
candidates cannot be distinguished by appearance alone.

\section{Diagnosing State-of-the-Art VLMs}
\label{sec:diag}

With \bench-bench, we diagnose SoTA VLMs' understanding of kinematic motion. For breadth, we evaluate 19 VLMs in total. Of these, nine are proprietary models from
Google (Gemini~4 Argon, Gemini 3.6 Flash, Gemini 3.5 Flash, and Gemini 3.1
Flash Lite \cite{gemini2023,google2025gemini3,google2026gemini4argon}), OpenAI (GPT-6-luna \cite{openai2026gpt6},
5.6-luna \cite{openai2026gpt56}, and 4.1-mini \cite{openai2025gpt41}), and Anthropic (Claude Sonnet 5.5
\cite{anthropic2026sonnet55} and Haiku 5.5 \cite{anthropic2026haiku55}). The rest are open-source, three of them large (Qwen 3.8 27B
\cite{qwen38}, Qwen3-VL-30B-A3B \cite{qwen3vl}, Gemma-4 26B-A4B
\cite{gemma4}) and seven mid-sized or compact open models (Qwen3-VL 8B and
4B \cite{qwen3vl}, Gemma-4 12B \cite{gemma4}, Gemma-3 12B and 4B
\cite{gemma3}, InternVL3-8B \cite{zhu2025internvl3}, and Qwen2.5-VL-7B
\cite{qwen25vl}). All models receive 12 uniformly sampled frames per video, save for Gemma models and InternVL3-8B, which receive 6 for questions with more than 3 videos due to memory constraints. Proprietary models use temperature~0. 

\subsection{Main findings}
\label{sec:findings}

We showcase the evaluation results of all models on the full 12K \bench-bench in \cref{fig:t1}.
Open models stay near chance overall (22.1-33.9\%), while the strongest
proprietary models reach 73.4-81.3\%. We see stronger VLMs start to
understand motion with appearance- and viewpoint-invariance, with room to
grow for the latter.

\begin{figure}[t]
  \centering
  \includegraphics[width=0.9\columnwidth]{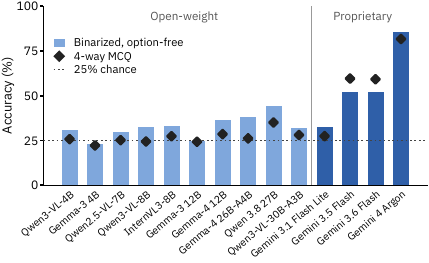}
  \vspace{-0.8em}
  \caption{\textbf{Results hold without option order.} Accuracy when each
  question is split into four yes/no queries, one per candidate (bars), \vs
  4-way multiple-choice accuracy (diamonds), for 14 models (\bench evaluations summarized from a category-balanced subset).
  Models without log-probabilities are scored from verbal confidences,
  which can tie.}
  \vspace{-1em}
  \label{fig:option_free}
\end{figure}

Note that several small models collapse onto one option letter on multi-video items
(\eg, Qwen2.5-VL-7B heavily skews towards ``D''), so their multi-video results are not interpretable. 
Even when answer option distributions are not skewed, open-source models of 4-30B parameters do not show proficiency on \bench-bench. 
These results are not an artifact of option order. When each question is
binarized into four yes/no queries, one per candidate, and the candidate
with the highest ``yes'' probability is chosen, accuracy barely changes
(\cref{fig:option_free}), and Gemini~4 Argon remains the strongest
(86.2\% binarized, 81.7\% 4-way MCQ).

\paragraph{Appearance changes are easier to handle than viewpoint changes.} Across families, the strongest proprietary models
match trajectories across environments almost perfectly on \bench-bench
(Gemini~4 98.9\%, Claude Sonnet 5.5 98.8\%, GPT-6-luna 97.7\%), mid-tier
ones reach 88.9-92.8\%, and the smallest fall to or below chance like open models. Under a change of camera perspective, these models
drop to 33.5-76.4\%, and under an ego-exo change to 26.8-48.0\%. Open models are
near or below chance on all three \benchsyn \VV splits, and their appearance
accuracy is often \emph{below} chance (as low as 2.7\%) because they fall
for the benchmark's appearance trap. In a controlled test, they pick the
distractor filmed in the query's own environment on 71-82\% of items,
whereas Gemini~4 Argon does so on 15\%. We include an in-depth confounder analysis in \cref{app:shortcuts}.

\paragraph{Real camera and ego-exo matching remain hard.} On \bench-bench's real counterparts,
every open model except Qwen 3.8 27B stays
near chance. Other proprietary models reach 31.3-70.9\%
on camera and 25.2-60.4\% on ego-exo changes. Gemini~4 reaches
about 80\% on both (81.3\% and 79.1\%), missing 1 out of 5 questions. Overall, model behavior on real videos closely mirrors that on the controlled synthetic video subset.

\begin{figure*}[t]
  \centering
  \includegraphics[width=1.0\textwidth]{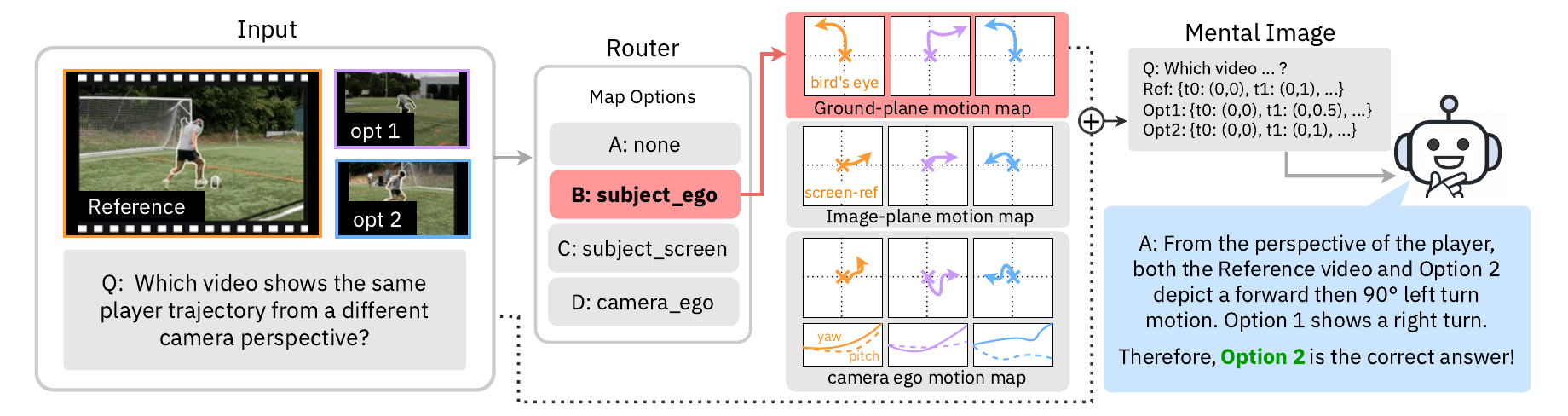}
  \vspace{-22pt}
  \caption{\textbf{Overview of \method.} The router selects a map per video;
  the selected skill builds a ground-plane, image-plane, or camera
  ego-motion map, which is rendered as text and given to the VLM with the
  frames and question.}
  \vspace{-1em}
  \label{fig:mapmaker}
\end{figure*}

\paragraph{Language about motion lives in the image plane.} On \bench-bench
\VT, larger proprietary models reach 83.7-98.9\% on camera-based descriptions but only 46.2-87.7\% on egocentric ones, and open models show the same gap. Exocentric descriptions fall somewhere in the middle (\cref{app:full}). This suggests that, linguistically, VLMs are biased towards image-plane descriptions of motion as opposed to those from the perspective of the moving entity.

We analyze robustness to clutter and camera motion in \cref{app:robust}, and find camera perturbations and degree of clutter have marginally negative effects on the accuracy of high-performing models.

\paragraph{Probing visual representations.}
\label{sec:probe}
To investigate whether these behavioral failures reflect how accessible
geometric motion information is in visual representations, we train probes
to recover image-plane and ground-plane trajectories from frozen VLM
features. Across three open-source models and nine probe variants from four
families, image-plane motion is consistently decoded more readily than
ground-plane motion (54.0-74.5\% \vs 16.4-20.8\% per-step accuracy from a
front view; \cref{app:probe_overview}). These findings suggest that
explicitly constructing ground-plane motion representations may be useful,
motivating \method. 

\section{\method}
\label{sec:method}

Given ground-plane motion appears hard to extract from open VLMs' visual
features (\cref{sec:probe}), 
an intuitive baseline method to improve their motion reasoning performance is to ease the perception bottleneck.
Motivated in part by the mental-imagery simulation of Abstract
Perspective Change \cite{lee2025perspective}, which uses vision tools to
build a rough 3D view of a scene, \method draws a linguistic, geometric map of the
motion trajectory for the language model to read. It works in three stages
(\cref{fig:mapmaker}): a map selector chooses the skill each video needs,
off-the-shelf vision tools and two small learned probes build the
corresponding map, and a renderer writes it as text. The VLM then only
reasons over these maps alongside the video and question, such as comparing
two paths or reading off a turn, without reconstructing 3D trajectories or
transforming between viewpoints itself.

\method is not entirely training-free: its tools are pretrained, its two
probes are trained on \bench-data subsets, and its metric scale relies on
domain priors (\cref{app:arch}). Its integration with the answering VLM,
however, is zero-shot by default, since the VLM only needs to read the map.

\paragraph{Stage 1: Routing to the map.}
\label{sec:router}
A static routing rule reads the question text and the number of videos, runs frame-based egocentric-video detector (\texttt{ego\_detect},
based on lens vignetting, aspect ratio, and motion statistics), and assigns
each video an outcome: \texttt{subject\_ego} (the subject's path
on the ground plane, in their own body frame), \texttt{subject\_screen} (the
subject's path in the image plane), \texttt{camera\_ego} (the motion of the camera or wearer), or
\texttt{none}. The three map types cover trajectory-level kinematics. This uses no VLM calls or dataset-specific
conditionals. 

\begin{table*}[t]
\centering
\scriptsize
\setlength{\tabcolsep}{3.5pt}
\renewcommand{\arraystretch}{0.82}
\caption{\textbf{Zero-shot \method maps on motion-geometry benchmarks} ($N=14{,}879$; \bench evaluations summarized from a category-balanced subset). Top-1 accuracy (\%) of frozen VLMs without (\emph{Vanilla}) and with \method maps (\emph{+Map}; change in points in parentheses). TOMATO and MotionBench use their direction/rotation and camera-motion categories. Gray: degenerate (\cref{sec:findings}).}
\vspace{-6pt}
\label{tab:t4_zeroshot_map_usage}
\begin{adjustbox}{max width=\linewidth}
\begin{tabular}{llcccccccc}
\toprule
 & & \multicolumn{2}{c}{\textbf{MEANDER}} & \multicolumn{2}{c}{\textbf{General Motion Across Time}} & \multicolumn{1}{c}{\textbf{Camera Motion}} & \multicolumn{1}{c}{\textbf{Indoor Navigation}} & \multicolumn{2}{c}{\textbf{Self-Driving}} \\
\cmidrule(lr){3-4} \cmidrule(lr){5-6} \cmidrule(lr){7-7} \cmidrule(lr){8-8} \cmidrule(lr){9-10}
\textbf{Model} & \textbf{Setting} & \textbf{syn} & \textbf{real} & \textbf{TOMATO} & \textbf{MotionBench} & \textbf{CamBench} & \textbf{VSI} & \textbf{EgoDyn} & \textbf{STS} \\
\midrule
 & Vanilla & 27.2 & 28.3 & 40.1 & 51.9 & 61.7 & 40.8 & 50.4 & 51.9 \\
\multirow{-2}{*}{Gemini 3.1 Flash Lite} & \cellcolor{RowBlue}+Map & \cellcolor{RowBlue}44.2 (\textcolor{MapGreen}{+17.0}) & \cellcolor{RowBlue}30.2 (\textcolor{MapGreen}{+1.9}) & \cellcolor{RowBlue}43.1 (\textcolor{MapGreen}{+3.0}) & \cellcolor{RowBlue}59.2 (\textcolor{MapGreen}{+7.3}) & \cellcolor{RowBlue}68.3 (\textcolor{MapGreen}{+6.6}) & \cellcolor{RowBlue}42.3 (\textcolor{MapGreen}{+1.5}) & \cellcolor{RowBlue}54.0 (\textcolor{MapGreen}{+3.6}) & \cellcolor{RowBlue}54.7 (\textcolor{MapGreen}{+2.8}) \\
\midrule
 & Vanilla & 28.2 & 27.4 & 37.6 & 57.1 & 64.1 & 51.0 & 50.5 & 47.2 \\
\multirow{-2}{*}{Qwen3-30B-A3B} & \cellcolor{RowBlue}+Map & \cellcolor{RowBlue}36.8 (\textcolor{MapGreen}{+8.6}) & \cellcolor{RowBlue}32.2 (\textcolor{MapGreen}{+4.8}) & \cellcolor{RowBlue}40.2 (\textcolor{MapGreen}{+2.6}) & \cellcolor{RowBlue}63.9 (\textcolor{MapGreen}{+6.8}) & \cellcolor{RowBlue}71.6 (\textcolor{MapGreen}{+7.5}) & \cellcolor{RowBlue}50.6 ($-$0.4) & \cellcolor{RowBlue}54.0 (\textcolor{MapGreen}{+3.5}) & \cellcolor{RowBlue}48.5 (\textcolor{MapGreen}{+1.3}) \\
\midrule
 & Vanilla & \textcolor{GapGray}{25.7} & 23.0 & 26.4 & 33.8 & 53.7 & 35.2 & 48.2 & 32.9 \\
\multirow{-2}{*}{Qwen2.5-7B} & \cellcolor{RowBlue}+Map & \cellcolor{RowBlue}\textcolor{GapGray}{28.3 (+2.6)} & \cellcolor{RowBlue}25.2 (\textcolor{MapGreen}{+2.2}) & \cellcolor{RowBlue}27.7 (\textcolor{MapGreen}{+1.3}) & \cellcolor{RowBlue}60.3 (\textcolor{MapGreen}{+26.5}) & \cellcolor{RowBlue}66.7 (\textcolor{MapGreen}{+13.0}) & \cellcolor{RowBlue}37.1 (\textcolor{MapGreen}{+1.9}) & \cellcolor{RowBlue}52.4 (\textcolor{MapGreen}{+4.2}) & \cellcolor{RowBlue}35.1 (\textcolor{MapGreen}{+2.2}) \\
 & Vanilla & 24.6 & 23.7 & 35.4 & 54.5 & 59.2 & 46.2 & 47.6 & 37.0 \\
\multirow{-2}{*}{Qwen3-8B} & \cellcolor{RowBlue}+Map & \cellcolor{RowBlue}32.2 (\textcolor{MapGreen}{+7.6}) & \cellcolor{RowBlue}29.6 (\textcolor{MapGreen}{+5.9}) & \cellcolor{RowBlue}39.9 (\textcolor{MapGreen}{+4.5}) & \cellcolor{RowBlue}63.4 (\textcolor{MapGreen}{+8.9}) & \cellcolor{RowBlue}67.9 (\textcolor{MapGreen}{+8.7}) & \cellcolor{RowBlue}44.4 ($-$1.8) & \cellcolor{RowBlue}49.5 (\textcolor{MapGreen}{+1.9}) & \cellcolor{RowBlue}38.7 (\textcolor{MapGreen}{+1.7}) \\
 & Vanilla & 25.9 & 24.8 & 32.5 & 43.9 & 55.7 & 41.0 & 44.6 & 40.6 \\
\multirow{-2}{*}{Qwen3-4B} & \cellcolor{RowBlue}+Map & \cellcolor{RowBlue}33.8 (\textcolor{MapGreen}{+7.9}) & \cellcolor{RowBlue}26.5 (\textcolor{MapGreen}{+1.7}) & \cellcolor{RowBlue}38.3 (\textcolor{MapGreen}{+5.8}) & \cellcolor{RowBlue}58.2 (\textcolor{MapGreen}{+14.3}) & \cellcolor{RowBlue}66.7 (\textcolor{MapGreen}{+11.0}) & \cellcolor{RowBlue}39.6 ($-$1.4) & \cellcolor{RowBlue}46.3 (\textcolor{MapGreen}{+1.7}) & \cellcolor{RowBlue}41.1 (\textcolor{MapGreen}{+0.5}) \\
 & Vanilla & 21.2 & 26.7 & 22.5 & 37.9 & 42.4 & 29.2 & 42.3 & 31.5 \\
\multirow{-2}{*}{Gemma3-4B} & \cellcolor{RowBlue}+Map & \cellcolor{RowBlue}23.5 (\textcolor{MapGreen}{+2.3}) & \cellcolor{RowBlue}30.9 (\textcolor{MapGreen}{+4.2}) & \cellcolor{RowBlue}24.4 (\textcolor{MapGreen}{+1.9}) & \cellcolor{RowBlue}52.5 (\textcolor{MapGreen}{+14.6}) & \cellcolor{RowBlue}61.4 (\textcolor{MapGreen}{+19.0}) & \cellcolor{RowBlue}29.2 (0.0) & \cellcolor{RowBlue}50.5 (\textcolor{MapGreen}{+8.2}) & \cellcolor{RowBlue}32.0 (\textcolor{MapGreen}{+0.5}) \\
 & Vanilla & 26.7 & 30.4 & 29.9 & 48.3 & 55.6 & 33.5 & 44.3 & 40.9 \\
\multirow{-2}{*}{InternVL3-8B} & \cellcolor{RowBlue}+Map & \cellcolor{RowBlue}31.3 (\textcolor{MapGreen}{+4.6}) & \cellcolor{RowBlue}29.1 ($-$1.3) & \cellcolor{RowBlue}34.4 (\textcolor{MapGreen}{+4.5}) & \cellcolor{RowBlue}64.7 (\textcolor{MapGreen}{+16.4}) & \cellcolor{RowBlue}68.2 (\textcolor{MapGreen}{+12.6}) & \cellcolor{RowBlue}34.7 (\textcolor{MapGreen}{+1.2}) & \cellcolor{RowBlue}48.5 (\textcolor{MapGreen}{+4.2}) & \cellcolor{RowBlue}41.5 (\textcolor{MapGreen}{+0.6}) \\
 & Vanilla & 23.8 & 26.7 & 20.0 & 39.5 & 48.6 & 34.4 & 46.1 & 37.0 \\
\multirow{-2}{*}{Gemma3-12B} & \cellcolor{RowBlue}+Map & \cellcolor{RowBlue}28.8 (\textcolor{MapGreen}{+5.0}) & \cellcolor{RowBlue}26.5 ($-$0.2) & \cellcolor{RowBlue}26.1 (\textcolor{MapGreen}{+6.1}) & \cellcolor{RowBlue}55.8 (\textcolor{MapGreen}{+16.3}) & \cellcolor{RowBlue}64.9 (\textcolor{MapGreen}{+16.3}) & \cellcolor{RowBlue}34.6 (\textcolor{MapGreen}{+0.2}) & \cellcolor{RowBlue}48.7 (\textcolor{MapGreen}{+2.6}) & \cellcolor{RowBlue}38.9 (\textcolor{MapGreen}{+1.9}) \\
 & Vanilla & 29.2 & 25.4 & 37.6 & 42.9 & 53.5 & 30.6 & 50.0 & 48.0 \\
\multirow{-2}{*}{Gemma4-12B} & \cellcolor{RowBlue}+Map & \cellcolor{RowBlue}43.1 (\textcolor{MapGreen}{+13.9}) & \cellcolor{RowBlue}30.9 (\textcolor{MapGreen}{+5.5}) & \cellcolor{RowBlue}37.7 (\textcolor{MapGreen}{+0.1}) & \cellcolor{RowBlue}58.2 (\textcolor{MapGreen}{+15.3}) & \cellcolor{RowBlue}66.9 (\textcolor{MapGreen}{+13.4}) & \cellcolor{RowBlue}34.6 (\textcolor{MapGreen}{+4.0}) & \cellcolor{RowBlue}51.3 (\textcolor{MapGreen}{+1.3}) & \cellcolor{RowBlue}49.6 (\textcolor{MapGreen}{+1.6}) \\
\midrule
\bottomrule
\end{tabular}
\end{adjustbox}
\vspace{-1em}
\end{table*}

\begin{table}[t]
\centering
\caption{\textbf{Further finetuning on \bench} (\VV accuracy, \%; category-balanced \bench). Vanilla rows give
accuracy; \emph{+ map} (zero-shot maps) and \emph{+ map + ft} give the change \vs vanilla. \emph{Overall} gives
accuracy after each step. Last row matches maps with Procrustes alignment, without a VLM.}
\vspace{-8pt}
\label{tab:t5_further_finetuning}
\footnotesize
\setlength{\tabcolsep}{3pt}
\begin{adjustbox}{max width=\linewidth}
\begin{tabular}{ll ccc cc c}
\toprule
 & & \multicolumn{3}{c}{\benchsyn} & \multicolumn{2}{c}{\benchreal} & \\
\cmidrule(lr){3-5} \cmidrule(lr){6-7}
Model & Setting & App & Cam & E-E & Cam & E-E & Overall \\
\midrule
 & Vanilla & 26.1 & 19.6 & 26.1 & 26.5 & 20.9 & 23.8 \\
 & \cellcolor{RowBlue}+ map & \cellcolor{RowBlue}\textcolor{MapGreen}{+8.7} & \cellcolor{RowBlue}\textcolor{MapGreen}{+4.3} & \cellcolor{RowBlue}\textcolor{MapGreen}{+0.9} & \cellcolor{RowBlue}\textcolor{MapGreen}{+6.1} & \cellcolor{RowBlue}\textcolor{MapGreen}{+5.6} & \cellcolor{RowBlue}29.0 \\
\multirow{-3}{*}{Qwen3-VL-8B} & + map + ft & \textbf{\textcolor{MapGreen}{+38.2}} & \textbf{\textcolor{MapGreen}{+8.7}} & \textbf{\textcolor{MapGreen}{+18.7}} & \textbf{\textcolor{MapGreen}{+14.8}} & \textbf{\textcolor{MapGreen}{+8.7}} & \textbf{41.7} \\
\midrule
 & Vanilla & 37.0 & 19.6 & 21.3 & 25.7 & 23.9 & 25.5 \\
 & \cellcolor{RowBlue}+ map & \cellcolor{RowBlue}\textcolor{MapGreen}{+15.2} & \cellcolor{RowBlue}\textcolor{MapGreen}{+6.5} & \cellcolor{RowBlue}\textcolor{MapGreen}{+6.5} & \cellcolor{RowBlue}\textcolor{MapGreen}{+4.7} & \cellcolor{RowBlue}$-$1.3 & \cellcolor{RowBlue}31.8 \\
\multirow{-3}{*}{Qwen3-VL-4B} & + map + ft & \textbf{\textcolor{MapGreen}{+27.8}} & \textbf{\textcolor{MapGreen}{+7.4}} & \textbf{\textcolor{MapGreen}{+13.5}} & \textbf{\textcolor{MapGreen}{+13.0}} & \textbf{\textcolor{MapGreen}{+3.9}} & \textbf{38.6} \\
\midrule
\multicolumn{2}{l}{Map only, Procrustes (no VLM)} & 86.5 & 46.5 & 36.5 & 43.7 & 28.7 & 48.4 \\
\bottomrule
\end{tabular}
\end{adjustbox}
\vspace{-1em}
\end{table}

\paragraph{Stage 2: Building the map.}
\label{sec:mapmaker}
Each skill combines off-the-shelf perception tools and outputs a 12-step path on an $8{\times}8$ grid. Skills~1 and~3 also use a small learned probe
(details in \cref{app:skills}). All skills share entity detection,
segmentation, and pose estimation (GroundingDINO
\cite{liu2024groundingdino}, SAM~2.1 \cite{ravi2025sam2}, ViTPose++
\cite{xu2023vitposeplus}).
\emph{Skill~1 (ground-plane motion)} lifts the tracked subject's
feet onto the ground plane estimated by VGGT-1B \cite{wang2025vggt} and
expresses the path in the subject's own frame, with facing direction from
Orient Anything \cite{wang2025orient}. \emph{Skill~2 (image-plane motion)}
tracks each person on screen with CoTracker3 \cite{karaev2024cotracker3}.
\emph{Skill~3 (camera ego-motion)} turns VGGT-1B camera poses into
camera path, turns, and zoom.

\paragraph{Stage 3: Rendering and answering.}
\label{sec:answerer}
A deterministic renderer writes each map as text (examples in
\cref{app:arch}). Any VLM then answers from the map text, the question, and
the video frames, and can optionally be finetuned with a LoRA adapter
\cite{hu2022lora} (\cref{sec:exp_finetune}). We give maps as text because
image renderings of the same paths help less (\cref{app:visual_maps}).

\subsection{Training data}
\label{sec:data}

Only the skill-1 and 3 probes and ,optionally, the answering VLM's LoRA adapter are trained.
\bench-data contains 119,864 trajectory-labeled videos with 89,763 question-answer items (\cref{fig:app_train_composition}).
We train on subsets of it: the probes on 10,794 videos and the LoRA adapter on 5,690 question-answer items from 16,296 videos (\cref{tab:training_data_summary}).
Its synthetic part contains 200 trajectories (100 single-person, 100
two-person).
Real video comes from ARKitScenes \cite{baruch2021arkitscenes}, Ego-Exo4D
\cite{grauman2024egoexo4d}, EgoHumans \cite{khirodkar2023egohumans}, CMU
Panoptic \cite{joo2015panoptic}, and web videos with calibrated pseudo-labels.
Synthetic video is rendered
with the \bench pipeline in Blender \cite{blender}. Training and benchmark
data share no videos, trajectories, avatars, scenes, or real-world takes.

\section{Experiments}
\label{sec:exp}

\paragraph{Benchmarks.} We evaluate on \bench-bench and six external benchmarks (14,879 questions in total; \bench evaluations here and below are summarized from a category-balanced subset with 230 items per category): the direction and rotation
categories of TOMATO \cite{shangguan2025tomato}, the camera-motion category
of MotionBench \cite{hong2025motionbench}, CameraBench
\cite{lin2025camerabench}, VSI-Bench \cite{yang2025thinking}, and the
self-driving benchmarks EgoDyn-Bench \cite{schaefer2026egodyn} and STSBench
\cite{fruhwirth2025stsbench}. The remaining categories of TOMATO and
MotionBench, together with EgoExoBench \cite{he2025egoexobench} and
TempCompass \cite{liu2024tempcompass}, mainly test action recognition
rather than motion in the kinematic sense, and serve as controls
(\cref{app:agnostic}).

\paragraph{Setup.} We use nine VLMs to test \method, shown in \cref{tab:t4_zeroshot_map_usage}.
We do not evaluate stronger proprietary models due to cost. Each model answers without
(\emph{Vanilla}) or with (\emph{+Map}) \method maps from the rule-based
selector, while model weights are frozen. For self-driving benchmarks,
\method uses its vehicle setting, which allows faster motion
(\cref{app:arch}). Further details are in \cref{app:eval}.

\subsection{Zero-shot maps on motion benchmarks}
\label{sec:exp_main}

\method maps improve most motion-related benchmarks for all VLMs, with
gains concentrated on specific motion capabilities. Averaged over the six
external benchmarks, gains range from +3.6 (Qwen3-VL-30B-A3B) to +8.2
points (Qwen2.5-VL-7B), and are largest on camera ego-motion: +6.6-19.0 on
CameraBench and +6.8-26.5 on MotionBench camera motion. On \bench-bench,
maps add 2.3-17.0 points on synthetic videos and $-1.3$ to +5.9 on real
ones. A free-form motion caption does not match these gains and lowers
CameraBench accuracy (\cref{app:caption}). VSI-Bench barely changes (+0.6),
since most of its questions concern static object layout, which the
camera's path does not describe. For self-driving, maps improve EgoDyn-Bench
for all nine models (+1.3 to +8.2) and STSBench slightly (+0.5 to +2.8), as
many driving questions concern other vehicles, which the skills describe
less directly than the ego car's own motion.

\paragraph{In summary, \method boosts VLMs at inference time without updating weights.} Maps help most where a question hinges on how the
camera moves (+12 to +14 points on average), moderately on the
motion of people across views (\bench) and on general motion direction
(TOMATO, MotionBench), and to lesser degrees on other benchmarks. By design, it primarily boosts dynamic motion understanding and not semantic and general reasoning. 

\begin{figure*}[t]
  \centering
  \includegraphics[width=\textwidth]{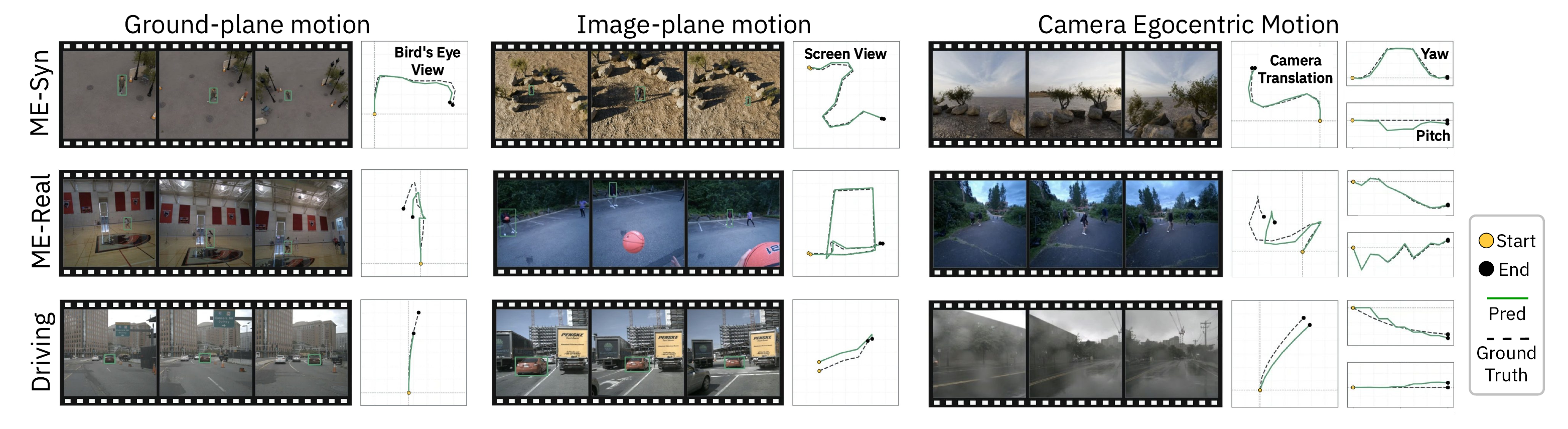}
  \vspace{-25pt}
  \caption{\textbf{\method maps on unseen real and synthetic videos.}
  Predicted maps (green, solid) \vs ground truth (black, dashed) for
  ground-plane motion (Skill~1), image-plane motion (Skill~2), and camera
  ego-motion with yaw and pitch (Skill~3), on \benchsyn, \benchreal, and
  driving videos. Yellow and black dots mark start and end.}
  \label{fig:maps}
  \vspace{-0.8em}
\end{figure*}

\paragraph{Ablations.} The appendix reports \method on motion-agnostic
benchmarks, where maps have little impact (\cref{app:agnostic}). We further ablate the
effect of the frame budget (\cref{app:frames}), text \vs visual maps (\cref{app:visual_maps}), answer consistency
under cyclic rotations of the options (\cref{app:option_order}), the contribution of each map
component (\cref{app:ablation}), as well as the runtime of each skill and tool choices (\cref{app:runtime}). Routing each question to the skill and making the map
adds about 2.3\,s to a single-video question on one A100 GPU (0.88\,s to 3.18\,s on Qwen3-8B), and maps are computed once
per video and reused. 

\subsection{Further finetuning on \bench}
\label{sec:exp_finetune}

Finetuning the answering VLM with a LoRA adapter on \bench-data, while keeping the same maps, further improves performance
(\cref{tab:t5_further_finetuning}). The adapter is trained for three epochs
on 5.7K VQA items, mixing 12, 4, or 2-frame inputs. Overall accuracy rises from 23.8\% (vanilla) to 29.0\% with
zero-shot maps and 41.7\% after finetuning on Qwen3-VL 8B, a further
+12.7 points over zero-shot maps, and from 25.5\% to 31.8\% and 38.6\% on
Qwen3-VL 4B (+6.8 over zero-shot maps).
\begin{figure}[b]
  \centering
  \vspace{-10pt}
\includegraphics[width=\columnwidth]{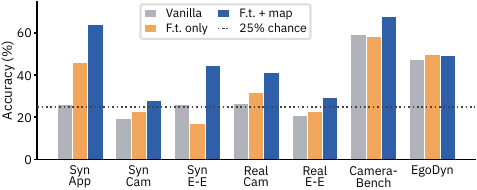}
  \vspace{-1.5em}
  \caption{\textbf{Finetuning gains require the maps.} Qwen3-VL 8B before
  finetuning, finetuned without maps, and finetuned with maps, using the
  same training items and recipe.}
  \vspace{-15pt}
  \label{fig:finetune_maps}
\end{figure}
Notably, these statistically significant gains do not come from naive finetuning.
Retraining the LoRA adapter on the same \bench-data subset without map text contributes much less, if at all, to Qwen3-VL 8B performance (\cref{fig:finetune_maps}, \cref{app:finetune_nomap}). 

Even after finetuning, performance is bottlenecked by weak language reasoning. Matching each
option's map to the reference map directly, with a Procrustes alignment
and no language model, reaches 48.4\% overall (last row of
\cref{tab:t5_further_finetuning}, \cref{app:geometry}), above
finetuned models. The LM could therefore take further
advantage of the maps. How much it does depends on the model, as stronger
models make better zero-shot use of the same maps (\cref{app:oracle}). And while
Procrustes alignment on our maps looks strong, VLMs with enough language
reasoning capacity that are given oracle maps match or far exceed it
(Gemma-4 12B: 79.7\% \vs 48.4\%), with Procrustes on oracle maps as the
ceiling (97.8\%; \cref{app:t7b}). Easing the perception bottleneck with
better geometric information therefore leaves substantial room for motion
reasoning to grow.

\begin{table}[t]
\centering
\small
\caption{\textbf{Motion-specialized VLMs \vs \method maps} on \bench \VV (category-balanced subset; accuracy, \%; change \vs base model). Q3-4B = Qwen3-VL-4B; Q2.5-7B =
Qwen2.5-VL-7B; Camb-S/P = Cambrian-S/P-7B.}
\vspace{-5pt}
\label{tab:t6_remedies}
\begin{adjustbox}{max width=\linewidth}
\begin{tabular}{llccc}
\toprule
\textbf{Size} & \textbf{Model} & \textbf{Syn} & \textbf{Real} & \textbf{All} \\
\midrule
 & Q3-4B (base) & 25.9 & 24.8 & 25.5 \\
 & \cellcolor{RowBlue}MotionAtlas & \cellcolor{RowBlue}27.5 \textcolor{MapGreen}{($+1.6$)} & \cellcolor{RowBlue}25.4 \textcolor{MapGreen}{($+0.6$)} & \cellcolor{RowBlue}26.7 \textcolor{MapGreen}{($+1.2$)} \\
\multirow{-3}{*}{$\sim$4B} & + map & 35.4 \textcolor{MapGreen}{\textbf{($+$9.5)}} & 26.5 \textcolor{MapGreen}{\textbf{($+$1.7)}} & 31.8 \textcolor{MapGreen}{\textbf{($+$6.3)}} \\
\midrule
 & \cellcolor{RowBlue}Q2.5-7B (base) & \cellcolor{RowBlue}25.5 & \cellcolor{RowBlue}23.0 & \cellcolor{RowBlue}24.5 \\
 & Motion-o & 24.2 ($-$1.3) & 25.0 \textcolor{MapGreen}{($+2.0$)} & 24.5 ($0.0$) \\
 & \cellcolor{RowBlue}+ map & \cellcolor{RowBlue}27.0 \textcolor{MapGreen}{\textbf{($+$1.5)}} & \cellcolor{RowBlue}25.2 \textcolor{MapGreen}{\textbf{($+$2.2)}} & \cellcolor{RowBlue}26.3 \textcolor{MapGreen}{\textbf{($+$1.8)}} \\
\cmidrule(l){2-5}
 & Camb-S (base) & 26.8 & 27.6 & 27.1 \\
\multirow{-5}{*}{$\sim$7B} & \cellcolor{RowBlue}Camb-P & \cellcolor{RowBlue}23.6 ($-$3.2) & \cellcolor{RowBlue}25.2 ($-$2.4) & \cellcolor{RowBlue}24.3 ($-$2.8) \\
\bottomrule
\end{tabular}
\end{adjustbox}
\vspace{-10pt}
\end{table}

\paragraph{Evaluating map accuracy.}
\label{sec:exp_maps}
\method's maps closely match ground truth on unseen real, synthetic, and
driving videos (\cref{fig:maps}): on 3,357 held-out clips, the subject's
path is within one grid cell 83.7\% (ground plane) and 89.3\% (image
plane) of the time, and camera motion is fully recovered in 90.8\% of
clips (\cref{tab:s2_mapmaker_r3_accuracy}). Noisy ground-truth maps raise
\bench accuracy from 23.7-31.8\% with our maps to 38.3-79.9\%, so better perception
would help, but how much depends on the model's language understanding
(\cref{app:oracle}).

\paragraph{Existing method comparisons.}
\label{sec:remedies}
Motion-specialized models, including Motion-o \cite{galoaa2026motiono},
MotionAtlas \cite{motionatlas2026}, and Cambrian-P \cite{yang2026cambrian} change overall \bench accuracy little
(\cref{tab:t6_remedies}). MotionAtlas-4B gains 1.2 points over its base,
Motion-o none, and Cambrian-P loses 2.8 points of performance from its base model (Cambrian-S \cite{yang2025cambrians}).
On the other hand, zero-shot \method maps improve their respective base models by
6.3 and 1.8 points. 

\paragraph{Limitations.}
\label{sec:limits}
\method's gains are uneven across task categories (\cref{sec:exp_main}),
its perception is imperfect, and long map text can hurt some models.
Finally, oracle maps improve accuracy far more than
ours (\cref{app:oracle}), so better perception remains the clearest path to
further gains.

\section{Conclusion}
\label{sec:conclusion}

In this work, we show through \bench that VLMs remain far from understanding perspective-invariant kinematic motion. Even frontier models handle appearance shifts far better than camera or ego-exo viewpoint changes, and describe motion in 2D image-plane terms. \method bridges this motion-geometry gap with situation-adapted spatial maps, extending the capacity of weak, open-source VLMs. \bench lays the foundation for advancing 3D motion understanding in VLMs beyond spurious semantics and appearance-reliant cues.

{
    \small
    \bibliographystyle{ieeenat_fullname}
    \bibliography{main}

@String(PAMI = {IEEE Trans. Pattern Anal. Mach. Intell.})

@String(IJCV = {Int. J. Comput. Vis.})

@String(CVPR= {IEEE Conf. Comput. Vis. Pattern Recog.})

@String(ICCV= {Int. Conf. Comput. Vis.})

@String(ECCV= {Eur. Conf. Comput. Vis.})

@String(NIPS= {Adv. Neural Inform. Process. Syst.})

@String(ICLR = {Int. Conf. Learn. Represent.})

@String(PAMI  = {IEEE TPAMI})

@String(IJCV  = {IJCV})

@String(CVPR  = {CVPR})

@String(ICCV  = {ICCV})

@String(ECCV  = {ECCV})

@String(NIPS  = {NeurIPS})

@String(ICLR  = {ICLR})

@String(COLM = {COLM})

@String(TMLR = {TMLR})

@article{kellman1983perception,
  title={Perception of partly occluded objects in infancy},
  author={Kellman, Philip J. and Spelke, Elizabeth S.},
  journal={Cognitive {P}sychology},
  volume={15},
  number={4},
  pages={483--524},
  year={1983},
}

@article{spelke1990principles,
  title={Principles of object perception},
  author={Spelke, Elizabeth S.},
  journal={Cognitive {S}cience},
  volume={14},
  number={1},
  pages={29--56},
  year={1990},
}

@book{piaget1956child,
  title     = {The Child's Conception of Space},
  author    = {Piaget, Jean and Inhelder, B{\"a}rbel},
  publisher = {Routledge \& Kegan Paul},
  year      = {1956}
}

@article{flavell1981young,
  title={Young children's knowledge about visual perception: Further evidence for the Level 1--Level 2 distinction},
  author={Flavell, John H. and Everett, Barbara A. and Croft, Karen and Flavell, Eleanor R},
  journal={{Developmental psychology}},
  volume={17},
  number={1},
  pages={99},
  year={1981},
}

@article{qwen3vl,
  title   = {{Qwen3-VL} Technical Report},
  author  = {{Qwen Team}},
  journal = {arXiv preprint arXiv:2511.21631},
  year    = {2025}
}

@article{qwen25vl,
  title   = {{Qwen2.5-VL} Technical Report},
  author  = {{Qwen Team}},
  journal = {arXiv preprint arXiv:2502.13923},
  year    = {2025}
}

@article{gemma3,
  title   = {{Gemma 3} Technical Report},
  author  = {{Gemma Team}},
  journal = {arXiv preprint arXiv:2503.19786},
  year    = {2025}
}

@article{gemini2023,
  title   = {Gemini: A Family of Highly Capable Multimodal Models},
  author  = {{Gemini Team}},
  journal = {arXiv preprint arXiv:2312.11805},
  year    = {2023}
}

@article{gemma4,
  title={Gemma 4 technical report},
  author={{Gemma Team}},
  journal={arXiv preprint arXiv:2607.02770},
  year={2026}
}

@misc{qwen38,
    title = {{Qwen3.8-Max}: A New Bar for Coding and Cowork},
    url = {https://qwen.ai/blog?id=qwen3.8},
    author = {{Qwen Team}},
    month = {August},
    year = {2026}
}

@misc{lee2026waydidmovediagnosing,
      title={Which Way Did It Move? Diagnosing and Overcoming Directional Motion Blindness in Video-LLMs}, 
      author={Jongseo Lee and Hyuntak Lee and Sunghun Kim and Sooa Kim and Jihoon Chung and Jinwoo Choi},
      year={2026},
      eprint={2605.22823},
      archivePrefix={arXiv},
      primaryClass={cs.CV},
      url={https://arxiv.org/abs/2605.22823}, 
}

@inproceedings{hong2025motionbench,
  title={{MotionBench}: Benchmarking and improving fine-grained video motion understanding for vision language models},
  author={Hong, Wenyi and Cheng, Yean and Yang, Zhuoyi and Wang, Weihan and Wang, Lefan and Gu, Xiaotao and Huang, Shiyu and Dong, Yuxiao and Tang, Jie},
  booktitle=CVPR,
  pages={8450--8460},
  year={2025},
}

@inproceedings{shangguan2025tomato,
  title={{TOMATO}: Assessing visual temporal reasoning capabilities in multimodal foundation models},
  author={Shangguan, Ziyao and Li, Chuhan and Ding, Yuxuan and Zheng, Yanan and Zhao, Yilun and Fitzgerald, Tesca and Cohan, Arman},
  booktitle=ICLR,
  pages={7593--7734},
  year={2025}
}

@inproceedings{liu2024tempcompass,
  title={{TempCompass}: Do video {LLMs} really understand videos?},
  author={Liu, Yuanxin and Li, Shicheng and Liu, Yi and Wang, Yuxiang and Ren, Shuhuai and Li, Lei and Chen, Sishuo and Sun, Xu and Hou, Lu},
  booktitle={ACL Findings},
  pages={8731--8772},
  year={2024}
}

@inproceedings{he2025egoexobench,
  title={{EgoExoBench}: A benchmark for first-and third-person view video understanding in {MLLMs}},
  author={He, Yuping and Huang, Yifei and Chen, Guo and Pei, Baoqi and Xu, Jilan and Lu, Tong and Pang, Jiangmiao},
  booktitle=NIPS,
  volume={38},
  year={2025}
}

@inproceedings{schaefer2026egodyn,
  title={{EgoDyn-Bench}: Evaluating Ego-Motion Understanding in Vision-Centric Foundation Models for Autonomous Driving},
  author={Sch{\"a}fer, Finn Rasmus and Gao, Yuan and Wang, Dingrui and Stauner, Thomas and G{\"u}nnemann, Stephan and Piccinini, Mattia and Schmidt, Sebastian and Betz, Johannes},
  booktitle=ECCV,
  pages={688--705},
  year={2026},
}

@article{fruhwirth2025stsbench,
  title={{STSBench}: A spatio-temporal scenario benchmark for multi-modal large language models in autonomous driving},
  author={Fruhwirth-Reisinger, Christian and Mali{\'c}, Du{\v{s}}an and Lin, Wei and Schinagl, David and Schulter, Samuel and Possegger, Horst},
  journal=NIPS,
  volume={38},
  year={2025}
}

@inproceedings{yang2025thinking,
  title={Thinking in space: How multimodal large language models see, remember, and recall spaces},
  author={Yang, Jihan and Yang, Shusheng and Gupta, Anjali W and Han, Rilyn and Fei-Fei, Li and Xie, Saining},
  booktitle=CVPR,
  pages={10632--10643},
  year={2025},
}

@article{lin2025camerabench,
  title={Towards understanding camera motions in any video},
  author={Lin, Zhiqiu and Cen, Siyuan and Jiang, Daniel and Karhade, Jay and Wang, Hewei and Mitra, Chancharik and Ling, Yu Tong Tiffany and Huang, Yuhan and Zawar, Rushikesh and Bai, Xue and others},
  journal=NIPS,
  volume={38},
  year={2025}
}

@article{motionatlas2026,
  title={{MotionAtlas}: Detailed Region Captioning for Motion-Centric Videos},
  author={Liu, Weisong and Wang, Haochen and Gao, Kuan and Wang, Yuhao and Zhou, Yikang and Ren, Zhongwei and Mai, Jacky and Wang, Anna and Li, Yanwei and Li, Jason and Zhang, Zhaoxiang},
  journal={arXiv preprint arXiv:2606.29531},
  year={2026}
}

@article{galoaa2026motiono,
  title={Motion-o: Trajectory-grounded video reasoning},
  author={Galoaa, Bishoy and Moezzi, Shayda and Bai, Xiangyu and Ostadabbas, Sarah},
  journal={arXiv preprint arXiv:2603.18856},
  year={2026}
}

@inproceedings{ribeiro2016should,
  title={``{Why Should I Trust You?}'' {E}xplaining the predictions of any classifier},
  author={Ribeiro, Marco Tulio and Singh, Sameer and Guestrin, Carlos},
  booktitle={ACM SIGKDD},
  pages={1135--1144},
  year={2016}
}

@article{zech2018variable,
  title={Variable generalization performance of a deep learning model to detect pneumonia in chest radiographs: a cross-sectional study},
  author={Zech, John R. and Badgeley, Marcus A. and Liu, Manway and Costa, Anthony B. and Titano, Joseph J. and Oermann, Eric Karl},
  journal={{PLOS} medicine},
  volume={15},
  number={11},
  year={2018},
}

@misc{cmu_mocap,
  author = {{Carnegie Mellon University Graphics Lab}},
  title = {{CMU Motion Capture Database}},
  howpublished = {\url{http://mocap.cs.cmu.edu/}},
  year = {2003}
}

@inproceedings{grauman2024egoexo4d,
  title={{Ego-Exo4D}: Understanding skilled human activity from first- and third-person perspectives},
  author={Grauman, Kristen and Westbury, Andrew and Torresani, Lorenzo and Kitani, Kris and Malik, Jitendra and Afouras, Triantafyllos and Ashutosh, Kumar and Baiyya, Vijay and Bansal, Siddhant and Boote, Bikram and others},
  booktitle=CVPR,
  pages={19383--19400},
  year={2024}
}

@inproceedings{joo2015panoptic,
  title={Panoptic studio: A massively multiview system for social motion capture},
  author={Joo, Hanbyul and Liu, Hao and Tan, Lei and Gui, Lin and Nabbe, Bart and Matthews, Iain and Kanade, Takeo and Nobuhara, Shohei and Sheikh, Yaser},
  booktitle=ICCV,
  pages={3334--3342},
  year={2015}
}

@inproceedings{khirodkar2023egohumans,
  title={{EgoHumans}: An egocentric {3D} multi-human benchmark},
  author={Khirodkar, Rawal and Bansal, Aayush and Ma, Lingni and Newcombe, Richard and Vo, Minh and Kitani, Kris},
  booktitle=ICCV,
  pages={19750--19762},
  year={2023},
}

@inproceedings{liu2024groundingdino,
  title={Grounding {DINO}: Marrying {DINO} with grounded pre-training for open-set object detection},
  author={Liu, Shilong and Zeng, Zhaoyang and Ren, Tianhe and Li, Feng and Zhang, Hao and Yang, Jie and Jiang, Qing and Li, Chunyuan and Yang, Jianwei and Su, Hang and others},
  booktitle=ECCV,
  pages={38--55},
  year={2024}
}

@inproceedings{ravi2025sam2,
  title={{SAM 2}: Segment anything in images and videos},
  author={Ravi, Nikhila and Gabeur, Valentin and Hu, Yuan-Ting and Hu, Ronghang and Ryali, Chaitanya and Ma, Tengyu and Khedr, Haitham and R{\"a}dle, Roman and Rolland, Chloe and Gustafson, Laura and others},
  booktitle=ICLR,
  pages={28085--28128},
  year={2025}
}

@inproceedings{wang2025orient,
  title={Orient {A}nything: Learning robust object orientation estimation from rendering {3D} models},
  author={Wang, Zehan and Zhang, Ziang and Pang, Tianyu and Du, Chao and Zhao, Hengshuang and Zhao, Zhou},
  booktitle={ICML},
  year={2025}
}

@inproceedings{shin2024wham,
  title={{WHAM}: Reconstructing world-grounded humans with accurate 3{D} motion},
  author={Shin, Soyong and Kim, Juyong and Halilaj, Eni and Black, Michael J.},
  booktitle=CVPR,
  pages={2070--2080},
  year={2024},
}

@inproceedings{hu2022lora,
  title={{LoRA}: Low-rank adaptation of large language models},
  author={Hu, Edward J. and Shen, Yelong and Wallis, Phillip and Allen-Zhu, Zeyuan and Li, Yuanzhi and Wang, Shean and Wang, Lu and Chen, Weizhu},
  booktitle=ICLR,
  year={2022}
}

@inproceedings{alain2016probes,
  title={Understanding intermediate layers using linear classifier probes},
  author={Guillaume Alain and Yoshua Bengio},
  booktitle=ICLR,
  year={2017}
}

@inproceedings{lee2025perspective,
  title={Perspective-aware reasoning in vision-language models via mental imagery simulation},
  author={Lee, Phillip Y. and Je, Jihyeon and Park, Chanho and Uy, Mikaela Angelina and Guibas, Leonidas and Sung, Minhyuk},
  booktitle=ICCV,
  pages={9241--9251},
  year={2025}
}

@inproceedings{karaev2024cotracker3,
  title={{CoTracker3}: Simpler and Better Point Tracking by Pseudo-Labeling Real Videos},
  author={Karaev, Nikita and Makarov, Yuri and Wang, Jianyuan and Neverova, Natalia and Vedaldi, Andrea and Rupprecht, Christian},
  booktitle=ICCV,
  pages={1--10},
  year={2025}
}

@article{xu2023vitposeplus,
  title={{ViTPose++}: Vision transformer for generic body pose estimation},
  author={Xu, Yufei and Zhang, Jing and Zhang, Qiming and Tao, Dacheng},
  journal=PAMI,
  volume={46},
  number={2},
  pages={1212--1230},
  year={2023}
}

@inproceedings{wang2025vggt,
  title={{VGGT}: Visual geometry grounded transformer},
  author={Wang, Jianyuan and Chen, Minghao and Karaev, Nikita and Vedaldi, Andrea and Rupprecht, Christian and Novotny, David},
  booktitle=CVPR,
  pages={5294--5306},
  year={2025}
}

@article{engel2023aria,
  title={Project {Aria}: A new tool for egocentric multi-modal {AI} research},
  author={Engel, Jakob and Somasundaram, Kiran and Goesele, Michael and Sun, Albert and Gamino, Alexander and Turner, Andrew and Talattof, Arjang and Yuan, Arnie and Souti, Bilal and Meredith, Brighid and others},
  journal={arXiv preprint arXiv:2308.13561},
  year={2023}
}

@misc{blender,
 title={Blender},
 author={{Blender Development Team}},
 howpublished={\url{https://www.blender.org}},
 year={2024}
}

@article{zhu2025internvl3,
  title={{InternVL3}: Exploring advanced training and test-time recipes for open-source multimodal models},
  author={Zhu, Jinguo and Wang, Weiyun and Chen, Zhe and Liu, Zhaoyang and Ye, Shenglong and Gu, Lixin and Tian, Hao and Duan, Yuchen and Su, Weijie and Shao, Jie and others},
  journal={arXiv preprint arXiv:2504.10479},
  year={2025}
}

@inproceedings{wang2024tram,
  title={{TRAM}: Global trajectory and motion of {3D} humans from in-the-wild videos},
  author={Wang, Yufu and Wang, Ziyun and Liu, Lingjie and Daniilidis, Kostas},
  booktitle=ECCV,
  pages={467--487},
  year={2024},
}

@article{meltzoff1988deferred,
  title={Infant imitation after a 1-week delay: Long-term memory for novel acts and multiple stimuli.},
  author={Meltzoff, Andrew N.},
  journal={{Developmental Psychology}},
  volume={24},
  number={4},
  pages={470},
  year={1988},
}

@article{heyes2001causes,
  title={Causes and consequences of imitation},
  author={Heyes, Cecilia},
  journal={{Trends in Cognitive Sciences}},
  volume={5},
  number={6},
  pages={253--261},
  year={2001},
}

@inproceedings{yang2025cambrians,
  title={{Cambrian-S}: Towards spatial supersensing in video},
  author={Yang, Shusheng and Yang, Jihan and Huang, Pinzhi and Brown, Ellis and Yang, Zihao and Yu, Yue and Tong, Shengbang and Zheng, Zihan and Xu, Yifan and Wang, Muhan and others},
  booktitle=ICLR,
  volume={2026},
  pages={78185--78225},
  year={2026}
}

@article{oquab2024dinov2,
  title={{DINOv2}: Learning robust visual features without supervision},
  author={Oquab, Maxime and Darcet, Timoth{\'e}e and Moutakanni, Th{\'e}o and Vo, Huy and Szafraniec, Marc and Khalidov, Vasil and Fernandez, Pierre and Haziza, Daniel and Massa, Francisco and El-Nouby, Alaaeldin and others},
  journal=TMLR,
  year={2024}
}

@article{blattmann2023svd,
  title={Stable video diffusion: Scaling latent video diffusion models to large datasets},
  author={Blattmann, Andreas and Dockhorn, Tim and Kulal, Sumith and Mendelevitch, Daniel and Kilian, Maciej and Lorenz, Dominik and Levi, Yam and English, Zion and Voleti, Vikram and Letts, Adam and others},
  journal={arXiv preprint arXiv:2311.15127},
  year={2023}
}

@inproceedings{yang2025cogvideox,
  title={{CogVideoX}: Text-to-video diffusion models with an expert transformer},
  author={Yang, Zhuoyi and Teng, Jiayan and Zheng, Wendi and Ding, Ming and Huang, Shiyu and Xu, Jiazheng and Yang, Yuanming and Hong, Wenyi and Zhang, Xiaohan and Feng, Guanyu and others},
  booktitle=ICLR,
  pages={83048--83077},
  year={2025}
}

@article{wan2025,
  title={{WAN}: Open and advanced large-scale video generative models},
  author={{Wan Team}},
  journal={arXiv preprint arXiv:2503.20314},
  year={2025}
}

@inproceedings{tang2023dift,
  title={Emergent correspondence from image diffusion},
  author={Tang, Luming and Jia, Menglin and Wang, Qianqian and Phoo, Cheng Perng and Hariharan, Bharath},
  booktitle=NIPS,
  volume={36},
  pages={1363--1389},
  year={2023}
}

@inproceedings{tesch2025bedlam2,
  title={{BEDLAM2.0}: Synthetic humans and cameras in motion},
  author={Tesch, Joachim and Becherini, Giorgio and Achar, Prerana and Yiannakidis, Anastasios and Kocabas, Muhammed and Patel, Priyanka and Black, Michael},
  booktitle=NIPS,
  volume={38},
  year={2025}
}

@article{varol2021surreact,
  title={Synthetic humans for action recognition from unseen viewpoints},
  author={Varol, G{\"u}l and Laptev, Ivan and Schmid, Cordelia and Zisserman, Andrew},
  journal=IJCV,
  volume={129},
  number={7},
  pages={2264--2287},
  year={2021}
}

@inproceedings{li2024egogen,
  title={{EgoGen}: An egocentric synthetic data generator},
  author={Li, Gen and Zhao, Kaifeng and Zhang, Siwei and Lyu, Xiaozhong and Dusmanu, Mihai and Zhang, Yan and Pollefeys, Marc and Tang, Siyu},
  booktitle=CVPR,
  pages={14497--14509},
  year={2024}
}

@inproceedings{ray2024sat,
  title={{SAT}: Dynamic spatial aptitude training for multimodal language models},
  author={Ray, Arijit and Duan, Jiafei and Brown, Ellis and Tan, Reuben and Bashkirova, Dina and Hendrix, Rose and Ehsani, Kiana and Kembhavi, Aniruddha and Plummer, Bryan A. and Krishna, Ranjay and others},
  booktitle=COLM,
  year={2025}
}

@article{brown2025simsv,
  title={{SIMS-V}: Simulated instruction-tuning for spatial video understanding},
  author={Brown, Ellis and Ray, Arijit and Krishna, Ranjay and Girshick, Ross and Fergus, Rob and Xie, Saining},
  journal={arXiv preprint arXiv:2511.04668},
  year={2025}
}

@article{chen2026seese3,
  title={{SeeSE3}: Emergence of {3D} Space in Vision Features},
  author={Chen, Caroline and Ebrahimi, Sayna and Kitashov, Fedor and Yang, Ming-Hsuan and Guibas, Leonidas and P{\u{a}}tr{\u{a}}ucean, Viorica and Ovsjanikov, Maks},
  journal={arXiv preprint arXiv:2607.14228},
  year={2026}
}

@misc{openai2025gpt41,
  title        = {Introducing {GPT-4.1} in the {API}},
  author       = {{OpenAI}},
  howpublished = {\url{https://openai.com/index/gpt-4-1/}},
  year         = {2025}
}

@inproceedings{hewitt2019control,
  title={Designing and interpreting probes with control tasks},
  author={Hewitt, John and Liang, Percy},
  booktitle={EMNLP-IJCNLP},
  pages={2733--2743},
  year={2019}
}

@inproceedings{baruch2021arkitscenes,
  title={{ARK}it{S}cenes: A Diverse Real-World Dataset For {3D} Indoor Scene Understanding Using Mobile {RGB-D} Data},
  author = {Gilad Baruch and Zhuoyuan Chen and Afshin Dehghan and Tal Dimry and Yuri Feigin and Peter Fu and Thomas Gebauer and Brandon Joffe and Daniel Kurz and Arik Schwartz and Elad Shulman},
  booktitle=NIPS,
  year={2021},
}

@inproceedings{yang2026cambrian,
  title={{Cambrian-P}: Pose-grounded video understanding},
  author={Yang, Jihan and Zhao, Zifan and Pan, Xichen and Yang, Shusheng and Zhang, Junyi and Xu, Hu and Li, Shang-Wen and Xie, Saining},
  booktitle=ECCV,
  pages={312--333},
  year={2026}
}

@misc{google2025gemini3,
  author       = {{Google}},
  title        = {Gemini 3},
  howpublished = {\url{https://blog.google/products-and-platforms/products/gemini/gemini-3/}},
  year         = {2025}
}

@misc{google2026gemini4argon,
  author       = {{Google DeepMind}},
  title        = {{Gemini 4 Argon}},
  howpublished = {\url{https://deepmind.google/models/model-cards/gemini-4-argon/}},
  year         = {2026}
}

@misc{openai2026gpt6,
  author       = {{OpenAI}},
  title        = {{Introducing {GPT-6} Sol} and {Luna}},
  howpublished = {\url{https://openai.com/index/introducing-gpt-6-sol-and-luna/}},
  year         = {2026}
}

@misc{openai2026gpt56,
  author       = {{OpenAI}},
  title        = {{GPT-5.6}},
  howpublished = {\url{https://openai.com/index/gpt-5-6/}},
  year         = {2026}
}

@misc{anthropic2026haiku55,
  author       = {{Anthropic}},
  title        = {{Claude Haiku 5.5}},
  howpublished = {\url{https://www.anthropic.com/claude-haiku-5-5}},
  year         = {2026}
}

@misc{anthropic2026sonnet55,
  author       = {{Anthropic}},
  title        = {{Claude Sonnet 5.5}},
  howpublished = {\url{https://www.anthropic.com/claude-sonnet-5-5}},
  year         = {2026}
}

@inproceedings{li2025stibench,
  title={{STI-Bench}: Are {MLLMs} ready for precise spatial-temporal world understanding?},
  author={Li, Yun and Zhang, Yiming and Lin, Tao and Liu, XiangRui and Cai, Wenxiao and Liu, Zheng and Zhao, Bo},
  booktitle=ICCV,
  pages={5622--5632},
  year={2025}
}

@article{zhang2025dsibench,
  title={{DSI-Bench}: A benchmark for dynamic spatial intelligence},
  author={Zhang, Ziang and Wang, Zehan and Zhang, Guanghao and Dai, Weilong and Xia, Yan and Yan, Ziang and Hong, Minjie and Zhao, Zhou},
  journal={arXiv preprint arXiv:2510.18873},
  year={2025}
}

@inproceedings{gao2026map2thought,
  title={{Map2Thought}: Explicit {3D} spatial reasoning via metric cognitive maps},
  author={Gao, Xiangjun and Zhang, Zhensong and Chen, Dave Zhenyu and Xu, Songcen and Quan, Long and P{\'e}rez-Pellitero, Eduardo and Jang, Youngkyoon},
  booktitle={CVPR Findings},
  year={2026}
}

@inproceedings{fan2025vlm3r,
  title={{VLM-3R}: Vision-language models augmented with instruction-aligned {3D} reconstruction},
  author={Fan, Zhiwen and Zhang, Jian and Li, Renjie and Zhang, Junge and Chen, Runjin and Hu, Hezhen and Wang, Kevin and Wang, Peihao and Qu, Huaizhi and Zhou, Shijie and others},
  booktitle=CVPR,
  pages={31054--31065},
  year={2026}
}

@article{ouyang2025spacer,
  title={{SpaceR}: Reinforcing {MLLMs} in video spatial reasoning},
  author={Ouyang, Kun and Liu, Yuanxin and Wu, Haoning and Liu, Yi and Zhou, Hao and Zhou, Jie and Meng, Fandong and Sun, Xu},
  journal={arXiv preprint arXiv:2504.01805},
  year={2025}
}
}

\clearpage
\appendix
\setcounter{figure}{0}\renewcommand{\thefigure}{A\arabic{figure}}
\setcounter{table}{0}\renewcommand{\thetable}{A\arabic{table}}
\crefalias{section}{appendix}
\crefalias{subsection}{subappendix}
\crefalias{subsubsection}{subsubappendix}

\onecolumn
\makeatletter\@ifundefined{leftlinenumbers}{}{\leftlinenumbers*}\makeatother
\begin{center}
  \Large
  \textbf{\thetitle}\\
  \vspace{0.5em}
  Supplementary Material \\
  \vspace{1.5em}
\end{center}

\section*{Appendix outline}
\begin{itemize}[leftmargin=0pt, label={}, itemsep=1pt]
  \item \hyperref[app:clutter]{\ref*{app:clutter}\enspace \textbf{Benchmark details}}\dotfill\pageref{app:clutter}
  \begin{itemize}[leftmargin=1.5em, label={}, itemsep=0pt]
    \item \hyperref[app:sec1]{\ref*{app:sec1}\enspace Environmental clutter taxonomy}\dotfill\pageref{app:sec1}
    \item \hyperref[app:sec2]{\ref*{app:sec2}\enspace Frame rate and retiming}\dotfill\pageref{app:sec2}
    \item \hyperref[app:artifacts]{\ref*{app:artifacts}\enspace Camera artifacts}\dotfill\pageref{app:artifacts}
    \item \hyperref[app:diversity]{\ref*{app:diversity}\enspace Kinematic Diversity}\dotfill\pageref{app:diversity}
  \end{itemize}
  \item \hyperref[app:full]{\ref*{app:full}\enspace \textbf{Full \bench results}}\dotfill\pageref{app:full}
  \item \hyperref[app:probe]{\ref*{app:probe}\enspace \textbf{Probing details}}\dotfill\pageref{app:probe}
  \begin{itemize}[leftmargin=1.5em, label={}, itemsep=0pt]
    \item \hyperref[app:probe_overview]{\ref*{app:probe_overview}\enspace Overview}\dotfill\pageref{app:probe_overview}
    \item \hyperref[app:sec3]{\ref*{app:sec3}\enspace Encoders}\dotfill\pageref{app:sec3}
    \item \hyperref[app:sec4]{\ref*{app:sec4}\enspace Probes and protocol}\dotfill\pageref{app:sec4}
    \item \hyperref[app:sec5]{\ref*{app:sec5}\enspace Trajectory matching (Probe~1)}\dotfill\pageref{app:sec5}
    \item \hyperref[app:sec6]{\ref*{app:sec6}\enspace Map construction (Probe~2)}\dotfill\pageref{app:sec6}
    \item \hyperref[app:sec7]{\ref*{app:sec7}\enspace Probing across layers}\dotfill\pageref{app:sec7}
    \item \hyperref[app:probe_strong]{\ref*{app:probe_strong}\enspace Stronger probes}\dotfill\pageref{app:probe_strong}
  \end{itemize}
  \item \hyperref[app:arch]{\ref*{app:arch}\enspace \textbf{\method implementation details}}\dotfill\pageref{app:arch}
  \begin{itemize}[leftmargin=1.5em, label={}, itemsep=0pt]
    \item \hyperref[app:sec8]{\ref*{app:sec8}\enspace Map text}\dotfill\pageref{app:sec8}
    \item \hyperref[app:sec9]{\ref*{app:sec9}\enspace Domain-specific motion priors}\dotfill\pageref{app:sec9}
    \item \hyperref[app:sec10]{\ref*{app:sec10}\enspace Map accuracy}\dotfill\pageref{app:sec10}
    \item \hyperref[app:sec11]{\ref*{app:sec11}\enspace Benchmark and training data}\dotfill\pageref{app:sec11}
  \end{itemize}
  \item \hyperref[app:eval]{\ref*{app:eval}\enspace \textbf{Evaluation details}}\dotfill\pageref{app:eval}
  \begin{itemize}[leftmargin=1.5em, label={}, itemsep=0pt]
    \item \hyperref[app:sec12]{\ref*{app:sec12}\enspace Frames}\dotfill\pageref{app:sec12}
    \item \hyperref[app:sec13]{\ref*{app:sec13}\enspace Resolution}\dotfill\pageref{app:sec13}
    \item \hyperref[app:sec14]{\ref*{app:sec14}\enspace Decoding}\dotfill\pageref{app:sec14}
    \item \hyperref[app:sec15]{\ref*{app:sec15}\enspace Settings}\dotfill\pageref{app:sec15}
  \end{itemize}
  \item \hyperref[app:extra]{\ref*{app:extra}\enspace \textbf{Additional experiments}}\dotfill\pageref{app:extra}
  \begin{itemize}[leftmargin=1.5em, label={}, itemsep=0pt]
    \item \hyperref[app:agnostic]{\ref*{app:agnostic}\enspace Motion-agnostic benchmark performance with \method}\dotfill\pageref{app:agnostic}
    \item \hyperref[app:frames]{\ref*{app:frames}\enspace Frame budget}\dotfill\pageref{app:frames}
    \item \hyperref[app:robust]{\ref*{app:robust}\enspace Robustness to clutter and camera motion}\dotfill\pageref{app:robust}
    \item \hyperref[app:oracle]{\ref*{app:oracle}\enspace Oracle maps}\dotfill\pageref{app:oracle}
    \item \hyperref[app:finetune_nomap]{\ref*{app:finetune_nomap}\enspace Finetuning with and without maps}\dotfill\pageref{app:finetune_nomap}
    \item \hyperref[app:caption]{\ref*{app:caption}\enspace Maps \vs motion captions}\dotfill\pageref{app:caption}
    \item \hyperref[app:geometry]{\ref*{app:geometry}\enspace Matching maps without a VLM}\dotfill\pageref{app:geometry}
    \item \hyperref[app:t7b]{\ref*{app:t7b}\enspace VLMs with oracle maps \vs map-only matching}\dotfill\pageref{app:t7b}
    \item \hyperref[app:visual_maps]{\ref*{app:visual_maps}\enspace Text \vs visual maps}\dotfill\pageref{app:visual_maps}
    \item \hyperref[app:shortcuts]{\ref*{app:shortcuts}\enspace Appearance shortcuts}\dotfill\pageref{app:shortcuts}
   \item \hyperref[app:temporal]{\ref*{app:temporal}\enspace Temporal input ablation}\dotfill\pageref{app:temporal}
    \item \hyperref[app:option_order]{\ref*{app:option_order}\enspace Option order}\dotfill\pageref{app:option_order}
    \item \hyperref[app:ablation]{\ref*{app:ablation}\enspace Map components}\dotfill\pageref{app:ablation}
    \item \hyperref[app:runtime]{\ref*{app:runtime}\enspace Runtime}\dotfill\pageref{app:runtime}
    \begin{itemize}[leftmargin=1.5em, label={}, itemsep=0pt]
      \item \hyperref[app:sec17]{\ref*{app:sec17}\enspace Faster tool choices}\dotfill\pageref{app:sec17}
    \end{itemize}
  \end{itemize}
\end{itemize}
\clearpage

\section{Benchmark details}
\label{app:clutter}

\subsection{Environmental clutter taxonomy}
\label{app:sec1}
\begin{itemize}
  \item \textbf{Clean.} No distractors; only the one or two tracked actors.
  \item \textbf{Clutter A.} Five moving non-human objects: a baseball,
  football, and soccer ball rolling across the scene, a rolling wheel rim,
  and a wheelchair translating 3.2-3.6\,m.
  \item \textbf{Clutter B.} Three stationary background people performing
  looped in-place animations at the periphery, at least 2.5\,m from the
  actors' paths.
  \item \textbf{Clutter C.} Three background pedestrians walking along the
  outer edges of the scene, at least 2.0\,m from the actors' paths.
  \item \textbf{Clutter D.} Six background people: three stationary and
  three walking.
\end{itemize}

\subsection{Frame rate and retiming}
\label{app:sec2}
Trajectories are rendered at 30\,FPS.
At inference, inputs are uniformly subsampled at 1\,FPS or to 8, 16, or 32
frames per clip. PTS retiming produces playback rates of $0.5\times$,
$0.75\times$, $1.0\times$, $1.25\times$, and $1.5\times$, perturbing cadence
without altering the kinematic definition of the action (\eg walking slowly
\vs briskly along the identical path).

\subsection{Camera artifacts}
\label{app:artifacts}
Artifacts are produced by moving the virtual camera inside the renderer
(\cref{tab:app_artifacts}). The training data also includes close-up
cameras and combined pan or zoom with jitter. Camera-based descriptions are
recomputed from the actor's new screen-space path.

\begin{table}[H]
  \centering
  \small
  \caption{\textbf{Camera-perturbation parameters} for the robustness
  renders (150 frames at 30\,FPS). Values are maxima: perturbations are
  scaled down when needed to keep the actors in frame, and by a further
  factor of 0.8 when jitter is combined with panning or zooming.}
  \label{tab:app_artifacts}
  \begin{tabular}{l l}
    \toprule
    Perturbation & Maximum magnitude \\
    \midrule
    Pan    & $\pm 6.8^\circ$ yaw and $\pm 4.2^\circ$ pitch over the clip (six sweep patterns) \\
    Zoom   & focal length 25-45\,mm around a 33\,mm base (up to $1.8\times$) \\
    Jitter & up to $1.95^\circ$ pitch, $2.25^\circ$ yaw, $1.10^\circ$ roll, and 8\,cm translation \\
           & (sum of four harmonics at 1.35-8.4\,Hz plus Gaussian tremor) \\
    \bottomrule
  \end{tabular}
\end{table}

\subsection{Kinematic Diversity}
\label{app:diversity}

\begin{figure}[H]
  \centering
  \includegraphics[width=\textwidth]{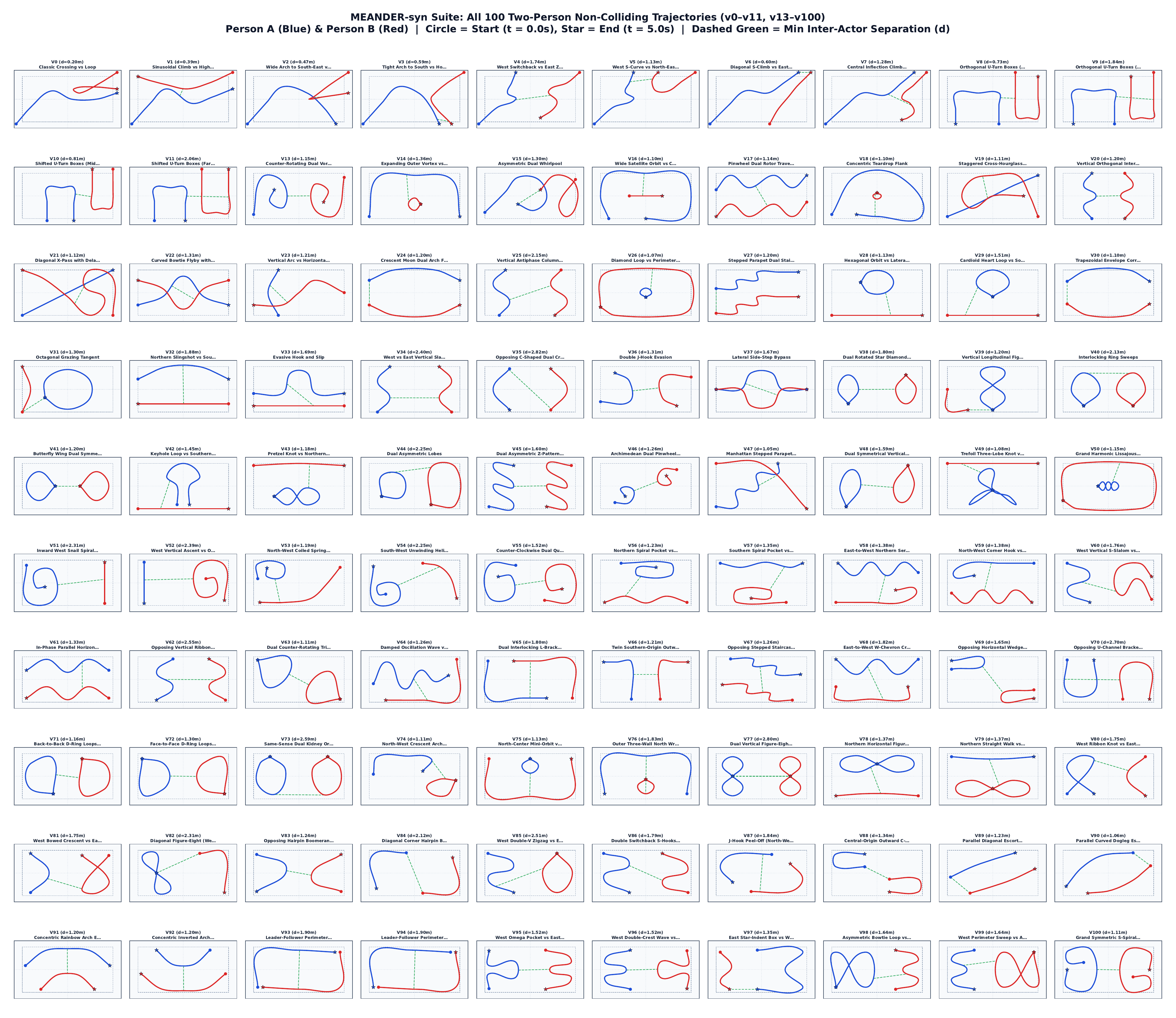}
  \caption{\textbf{All 100 two-person trajectories in \bench-bench} (top-down
  view; blue: person A, red: person B; circles mark the start and stars the
  end of each 5\,s track).}
  \label{fig:app_traj_div}
\end{figure}

\bench-bench uses 100 two-person, non-colliding trajectories (\cref{fig:app_traj_div}). Each
is a 5\,s, 30\,fps track per actor in a $5\times2.6$\,m corridor, rendered in
five scenes. Four statistics over the 200 actor tracks show that the set
spans a wide range of motion.

\paragraph{Speed and path length.} Path lengths range from 1.07 to
12.20\,m (mean 4.82\,m, SD 1.74\,m) and speeds from 0.21 to 2.44\,m/s
(mean 0.96\,m/s), both over an $11\times$ range. Within a pair, the faster
actor covers up to $9.5\times$ the distance of the slower one, and 36 of 100
pairs differ by more than $1.25\times$.

\paragraph{Shape.} Classifying each track by its heading profile, 51.5\% are
piecewise (multi-segment or sharp-turn) paths, 28.5\% continuous loops,
14.5\% S-curves, and 5.5\% single arcs. Initial headings cover all eight
compass directions (6.5-20.5\% each), and the trajectories group into 15
geometric families, from crossings and figure-eights to spirals, polygonal
paths, and leader-follower chases.

\paragraph{Pairwise distinctness.} Across all 4,950 trajectory pairs, the
mean permutation-invariant distance between pairs is 1.44\,m, and each
trajectory's nearest neighbor is on average 0.54\,m away. Using the same
criterion as the benchmark's distractor construction (per-actor RMS
distance of at least 0.30\,m), 4,948 of 4,950 pairs (99.96\%) are distinct.

\paragraph{Separation.} The two actors stay at least 1.05\,m apart
throughout in 93 of 100 trajectories (mean minimum clearance 1.48\,m), so
actors rarely occlude or touch each other.

\clearpage
\section{Full \bench results}
\label{app:full}

\cref{tab:meander_t1_12k_full} extends \cref{fig:t1}. it to all \benchsyn splits, adding the
exocentric description modes for \VT and \TV.
The pattern of the main paper holds. Camera-based descriptions are the
easiest for frontier models, while exocentric descriptions are somewhere in the middle between camera-based and egocentric descriptions.

\begin{table}[H]
\centering
\scriptsize
\caption{\textbf{Full \bench vanilla evaluation} on all 11 categories of
\bench-bench ($N=11{,}998$; accuracy, \%, 12 frames per video, no maps).
Macro = unweighted mean over the 11 categories. \underline{Underlined}:
significantly above 25\% chance. Gray: degenerate predictions.}
\label{tab:meander_t1_12k_full}
\setlength{\tabcolsep}{3.5pt}
\begin{adjustbox}{max width=\textwidth}
\begin{tabular}{llccccccccccc|cc}
\toprule
 & & \multicolumn{3}{c}{\textbf{MEANDER-syn V$\to$V ($3{,}846$)}} & \multicolumn{2}{c}{\textbf{MEANDER-real V$\to$V ($460$)}} & \multicolumn{3}{c}{\textbf{MEANDER-syn V$\to$T ($3{,}846$)}} & \multicolumn{3}{c|}{\textbf{MEANDER-syn T$\to$V ($3{,}846$)}} & \multicolumn{2}{c}{\textbf{Summary ($11{,}998$)}} \\
\cmidrule(lr){3-5} \cmidrule(lr){6-7} \cmidrule(lr){8-10} \cmidrule(lr){11-13} \cmidrule(lr){14-15}
\textbf{Group} & \textbf{Model} & \textbf{App} & \textbf{Cam} & \textbf{E-E} & \textbf{Cam} & \textbf{E-E} & \textbf{Cam} & \textbf{Ego} & \textbf{Exo} & \textbf{Cam} & \textbf{Ego} & \textbf{Exo} & \textbf{Overall} & \textbf{Macro} \\
 & & ($1{,}282$) & ($1{,}282$) & ($1{,}282$) & ($230$) & ($230$) & ($1{,}282$) & ($1{,}282$) & ($1{,}282$) & ($1{,}282$) & ($1{,}282$) & ($1{,}282$) & ($11{,}998$) & (11 cat.) \\
\midrule
 & Gemini 4 Argon & \underline{98.9} & \underline{67.6} & \underline{47.5} & \underline{81.3} & \underline{79.1} & \underline{98.9} & \underline{87.7} & \underline{94.3} & \underline{97.9} & \underline{61.2} & \underline{77.8} & \underline{81.3} & \underline{81.1} \\
 & Gemini 3.6 Flash & \cellcolor{RowBlue}\underline{90.8} & \cellcolor{RowBlue}\underline{51.4} & \cellcolor{RowBlue}\underline{39.2} & \cellcolor{RowBlue}\underline{70.9} & \cellcolor{RowBlue}\underline{56.5} & \cellcolor{RowBlue}\underline{88.0} & \cellcolor{RowBlue}\underline{50.2} & \cellcolor{RowBlue}\underline{52.5} & \cellcolor{RowBlue}\underline{78.2} & \cellcolor{RowBlue}\underline{35.6} & \cellcolor{RowBlue}\underline{50.6} & \cellcolor{RowBlue}\underline{59.8} & \cellcolor{RowBlue}\underline{60.3} \\
 & Gemini 3.5 Flash & \underline{88.9} & \underline{49.9} & \underline{39.9} & \underline{68.3} & \underline{56.1} & \underline{87.9} & \underline{49.3} & \underline{52.6} & \underline{77.5} & \underline{36.0} & \underline{50.6} & \underline{59.3} & \underline{59.7} \\
 & Gemini 3.1 Flash Lite & \cellcolor{RowBlue}25.3 & \cellcolor{RowBlue}27.1 & \cellcolor{RowBlue}27.6 & \cellcolor{RowBlue}\underline{31.3} & \cellcolor{RowBlue}25.2 & \cellcolor{RowBlue}\underline{39.4} & \cellcolor{RowBlue}24.8 & \cellcolor{RowBlue}28.9 & \cellcolor{RowBlue}\underline{32.4} & \cellcolor{RowBlue}23.5 & \cellcolor{RowBlue}25.4 & \cellcolor{RowBlue}\underline{28.3} & \cellcolor{RowBlue}\underline{28.3} \\
 & GPT-6-luna & \underline{97.7} & \underline{66.1} & \underline{39.2} & \underline{69.1} & \underline{54.3} & \underline{93.8} & \underline{64.0} & \underline{74.7} & \underline{95.9} & \underline{58.2} & \underline{75.2} & \underline{73.4} & \underline{71.7} \\
 & GPT-5.6-luna & \cellcolor{RowBlue}\underline{92.8} & \cellcolor{RowBlue}\underline{57.6} & \cellcolor{RowBlue}\underline{34.9} & \cellcolor{RowBlue}\underline{61.3} & \cellcolor{RowBlue}\underline{49.6} & \cellcolor{RowBlue}\underline{89.8} & \cellcolor{RowBlue}\underline{51.6} & \cellcolor{RowBlue}\underline{63.7} & \cellcolor{RowBlue}\underline{93.4} & \cellcolor{RowBlue}\underline{52.9} & \cellcolor{RowBlue}\underline{68.9} & \cellcolor{RowBlue}\underline{66.9} & \cellcolor{RowBlue}\underline{65.1} \\
 & GPT-4.1 Mini & 14.6 & 19.0 & 25.6 & \underline{38.7} & \underline{39.6} & \underline{31.5} & 26.9 & 26.4 & \underline{27.8} & 25.0 & 24.4 & 25.1 & \underline{27.2} \\
 & Claude Sonnet 5.5 & \cellcolor{RowBlue}\underline{98.8} & \cellcolor{RowBlue}\underline{76.4} & \cellcolor{RowBlue}\underline{48.0} & \cellcolor{RowBlue}\underline{67.0} & \cellcolor{RowBlue}\underline{60.4} & \cellcolor{RowBlue}\underline{94.1} & \cellcolor{RowBlue}\underline{66.2} & \cellcolor{RowBlue}\underline{73.5} & \cellcolor{RowBlue}\underline{95.9} & \cellcolor{RowBlue}\underline{57.8} & \cellcolor{RowBlue}\underline{76.0} & \cellcolor{RowBlue}\underline{75.8} & \cellcolor{RowBlue}\underline{74.0} \\
\multirow{-9}{*}{Proprietary (API)} & Claude Haiku 5.5 & \underline{89.6} & \underline{33.5} & 26.8 & \underline{50.9} & \underline{33.9} & \underline{83.7} & \underline{46.2} & \underline{54.3} & \underline{77.9} & \underline{31.3} & \underline{44.3} & \underline{53.7} & \underline{52.0} \\
\midrule
 & Qwen 3.8 27B & \cellcolor{RowBlue}22.8 & \cellcolor{RowBlue}21.1 & \cellcolor{RowBlue}25.4 & \cellcolor{RowBlue}\underline{47.0} & \cellcolor{RowBlue}\underline{43.9} & \cellcolor{RowBlue}\underline{72.4} & \cellcolor{RowBlue}\underline{29.2} & \cellcolor{RowBlue}\underline{36.2} & \cellcolor{RowBlue}\underline{38.1} & \cellcolor{RowBlue}26.7 & \cellcolor{RowBlue}\underline{28.8} & \cellcolor{RowBlue}\underline{33.9} & \cellcolor{RowBlue}\underline{35.6} \\
 & Qwen3-30B-A3B & 23.5 & 19.7 & 25.6 & 28.3 & 26.5 & \underline{48.7} & 25.1 & 28.0 & \underline{30.7} & \underline{27.7} & 26.3 & \underline{28.3} & \underline{28.2} \\
\multirow{-3}{*}{Large open} & Gemma4-26B-A4B & \cellcolor{RowBlue}11.9 & \cellcolor{RowBlue}23.9 & \cellcolor{RowBlue}24.6 & \cellcolor{RowBlue}27.8 & \cellcolor{RowBlue}24.3 & \cellcolor{RowBlue}\underline{45.2} & \cellcolor{RowBlue}27.1 & \cellcolor{RowBlue}\underline{28.9} & \cellcolor{RowBlue}26.3 & \cellcolor{RowBlue}25.5 & \cellcolor{RowBlue}25.2 & \cellcolor{RowBlue}\underline{26.5} & \cellcolor{RowBlue}\underline{26.4} \\
\midrule
 & Qwen3-8B & 24.3 & 20.4 & 26.0 & 26.5 & 20.9 & \underline{29.0} & 25.8 & 27.4 & 25.5 & 26.4 & 25.0 & 25.5 & 25.2 \\
 & Qwen3-4B & \cellcolor{RowBlue}\underline{30.9} & \cellcolor{RowBlue}17.9 & \cellcolor{RowBlue}24.6 & \cellcolor{RowBlue}25.7 & \cellcolor{RowBlue}23.9 & \cellcolor{RowBlue}\underline{27.8} & \cellcolor{RowBlue}24.8 & \cellcolor{RowBlue}24.3 & \cellcolor{RowBlue}26.0 & \cellcolor{RowBlue}26.6 & \cellcolor{RowBlue}23.6 & \cellcolor{RowBlue}25.2 & \cellcolor{RowBlue}25.1 \\
 & Gemma4-12B & \underline{33.6} & 25.8 & 25.2 & 27.4 & 23.5 & \underline{40.6} & 27.9 & 27.5 & \underline{27.8} & 25.7 & 25.7 & \underline{28.7} & \underline{28.3} \\
 & Gemma3-12B & \cellcolor{RowBlue}16.4 & \cellcolor{RowBlue}24.1 & \cellcolor{RowBlue}24.8 & \cellcolor{RowBlue}\underline{30.4} & \cellcolor{RowBlue}23.0 & \cellcolor{RowBlue}25.7 & \cellcolor{RowBlue}25.1 & \cellcolor{RowBlue}25.4 & \cellcolor{RowBlue}26.5 & \cellcolor{RowBlue}25.6 & \cellcolor{RowBlue}25.3 & \cellcolor{RowBlue}24.4 & \cellcolor{RowBlue}24.8 \\
 & Gemma3-4B & 2.7 & 18.3 & 25.5 & 23.0 & \underline{30.4} & 24.4 & 25.6 & 25.3 & 25.8 & 23.8 & 26.4 & 22.1 & 22.8 \\
 & InternVL3-8B & \cellcolor{RowBlue}26.5 & \cellcolor{RowBlue}21.6 & \cellcolor{RowBlue}24.3 & \cellcolor{RowBlue}\underline{30.0} & \cellcolor{RowBlue}\underline{30.9} & \cellcolor{RowBlue}\underline{34.0} & \cellcolor{RowBlue}26.5 & \cellcolor{RowBlue}27.3 & \cellcolor{RowBlue}25.4 & \cellcolor{RowBlue}25.4 & \cellcolor{RowBlue}25.4 & \cellcolor{RowBlue}\underline{26.4} & \cellcolor{RowBlue}\underline{27.0} \\
\multirow{-7}{*}{Mid / compact open} & Qwen2.5-7B & \textcolor{GapGray}{25.1} & \textcolor{GapGray}{25.1} & \textcolor{GapGray}{25.0} & 19.6 & 26.5 & \underline{28.1} & 25.5 & 26.5 & \textcolor{GapGray}{23.6} & \textcolor{GapGray}{25.1} & \textcolor{GapGray}{25.1} & 25.4 & 25.0 \\
\bottomrule
\end{tabular}
\end{adjustbox}
\end{table}

\clearpage
\section{Probing details}
\label{app:probe}

\subsection{Overview}
\label{app:probe_overview}

\begin{figure}[H]
  \centering
  \includegraphics[width=0.6\textwidth]{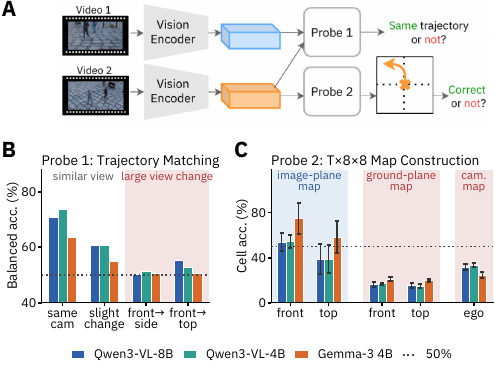}
    \caption{\textbf{Decoding motion from visual encodings.} \textbf{A}:~Probe~1 decides
  whether two videos show the same trajectory; Probe~2 constructs a
  $T{\times}8{\times}8$ maps from videos. \textbf{B}: MLP probes on dense $L_0$ features. \textbf{C}: Mean and 95\% interval
  over five best of nine probe variants. 
  Further results in the following subsections.}
  \label{fig:probe}
  \label{fig:probe_results}
\end{figure}

To understand why models can match appearance but not viewpoint, we conduct a probing analysis on their vision encodings as shown in \cref{fig:probe}A, per \cite{alain2016probes}. Specifically, we train various linear/nonlinear probes on the frozen vision-encoder
outputs ($L_0$) of Qwen3-VL 8B and 4B and Gemma-3 4B, using dense features
that keep a $4{\times}4$ spatial patch grid plus a global token. All probes are trained on synthetic videos and tested on
held-out trajectories and environments. To ensure the result is not probe-dependent, we try nine probe variants from four families at five
depths of each VLM: a two-layer MLP per \cite{chen2026seese3}, larger residual MLPs,
camera-conditioned MLPs that receive a camera-ID embedding or features
warped to a bird's-eye view, and cross-attention decoders over
unpooled visual tokens. We expand experimental details in \cref{app:probe_strong}. 

\subsubsection{Same motion, different view}
 Probe~1 is trained to answer whether two videos
show the same trajectory. With the same camera in a new environment,
nonlinear probes reach up to 73.6\% balanced accuracy and a
slight camera change (about $12^\circ$ of pitch) still allows up to 60.8\%.
After a $90^\circ$ change of yaw or a $70^\circ$ change of pitch, every
probe falls to 50.4-55.2\%, essentially chance.

\subsubsection{2D maps are decodable, 3D maps much less so}
 Probe~2 is trained to construct a $T{\times}8{\times}8$ trajectory map. Across the five
best probes per model, the image-plane screen map is recovered from a front view with
54.0-74.5\% per-step accuracy, but the ground-plane map only with
16.4-20.8\%. Larger and camera-conditioned probes, other encoders, and
later layers do not close this gap (\cref{app:probe_strong,app:sec3}). 3D motion may still
be present in the features, but it is far less accessible than 2D motion,
in line with the finding in \cref{sec:findings} that even frontier models
match camera-based descriptions more reliably than egocentric ones.

\subsection{Encoders}
\label{app:sec3}
Beyond the vision encoders of three VLMs (Qwen3-VL 8B
and 4B, Gemma-3 4B), we probe a self-supervised image encoder, DINOv2-L
\cite{oquab2024dinov2}, applied independently to each frame, and three video
diffusion models (VDMs), SVD-XT \cite{blattmann2023svd}, CogVideoX-2B
\cite{yang2025cogvideox}, and Wan2.1-1.3B \cite{wan2025}. For the VDMs, we
extract diffusion features \cite{tang2023dift} from a mid-depth denoiser
block at a small, fixed noise level in a single forward pass; changing the
block, seed, or timestep changes results by at most a few points. Features
are pooled to a $4{\times}4$ spatial grid and projected to 128 dimensions
for every encoder.

\subsection{Probes and protocol}
\label{app:sec4}
We train linear probes and one- and
two-layer MLP probes. Same-trajectory probes are fit, together with their
decision thresholds, on seen exocentric cameras (front, back, side;
top-down held out) and evaluated on 12 unseen trajectories in 5 unseen
environments. Map probes are trained on all four exocentric views (2,000
clips, two-fold cross-validation over held-out trajectories) and evaluated
on held-out front and top-down clips ($N=500$ each); the egocentric column
uses six-fold leave-one-trajectory-family-out cross-validation ($N=120$).
2D screen targets project the 3D ground trajectory through a fitted
ground-plane homography, which agrees with 2D silhouette centroids within
one cell for 99.6\% (front) and 98.6\% (top-down) of frames.

\subsection{Trajectory matching on various model architectures (Probe~1)}
\label{app:sec5}
\begin{figure}[H]
  \centering
  \includegraphics[width=\textwidth]{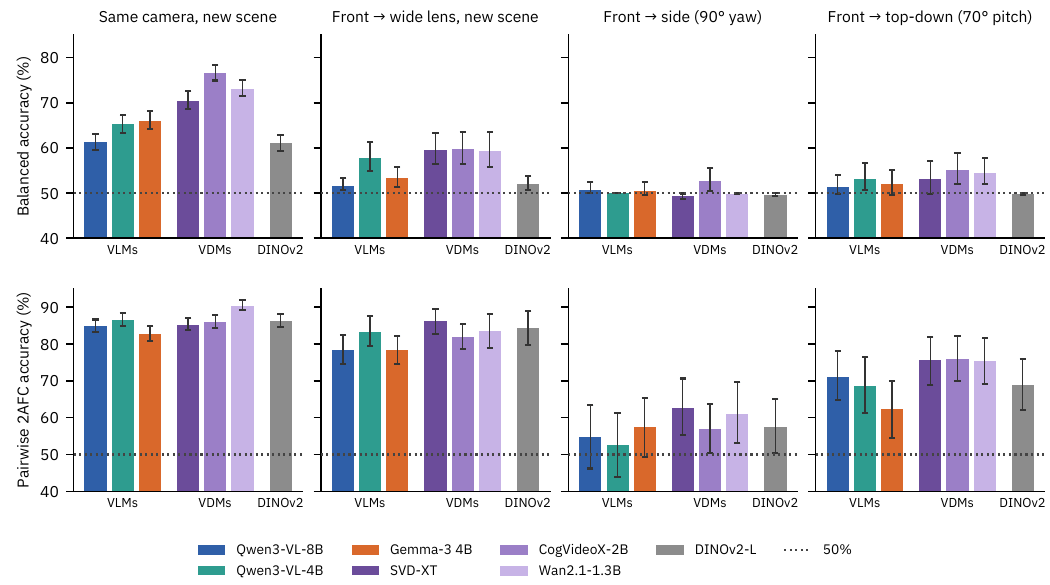}
  \caption{\textbf{Probe~1 (trajectory matching) across encoders}
  (two-layer MLP probes on dense features; 95\% bootstrap intervals). Top:
  balanced accuracy with a threshold fit on training cameras. Bottom:
  threshold-free pairwise (2AFC) accuracy. VDMs = video diffusion models.}
  \label{fig:app_probe1}
\end{figure}

\cref{fig:app_probe1} asks
whether two videos show the same trajectory, using two-layer MLP probes.
With a fixed threshold (top row), every encoder is above chance for the
same camera, but all fall to 49-55\% after a $90^\circ$ or $70^\circ$
change of viewpoint. A threshold-free pairwise test (bottom row), which
asks which of two candidates matches the query, shows that some cross-view
signal remains: VDMs reach 76\% and DINOv2 69\% from front to top-down
views, compared with 63-71\% for the VLM encoders, but only 53-63\%
from front to side views.

\subsection{Map construction on various model architectures (Probe~2)}
\label{app:sec6}
\begin{figure}[H]
  \centering
  \includegraphics[width=\textwidth]{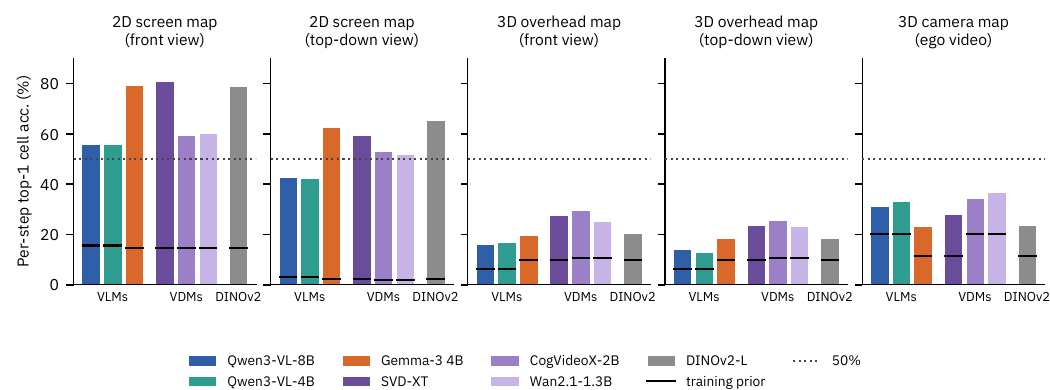}
  \caption{\textbf{Probe~2 ($T{\times}8{\times}8$ map construction) across
  encoders} (two-layer MLP probes on dense features). Black ticks mark each
  encoder's training-prior accuracy. VDMs = video diffusion models.}
  \label{fig:app_probe2}
\end{figure}

\cref{fig:app_probe2} asks probes to
construct the $T{\times}8{\times}8$ trajectory map. Every encoder recovers
the 2D screen map well above its training prior (42-81\% from the front
and top-down views). The 3D overhead map in the subject's frame is harder
for all of them: VDMs, which model video over time, reach 23-29\%, about
2.5 times their prior, while DINOv2 (18-21\%) matches the VLM encoders
(13-19\%). The egocentric camera map stays at 23-37\%, close to the
priors of 11-20\%.

Taken together, for every encoder tested, including video diffusion
models trained to generate coherent motion, our probes do not recover
high-quality 3D trajectory information: the best 3D overhead maps remain
below 30\% per-step accuracy, far from the 2D screen maps that the same
features support. This bounds what these probes can extract, not what the
features contain.

\subsection{Probing across layers}
\label{app:sec7}
\begin{figure}[H]
  \centering
  \includegraphics[width=\textwidth]{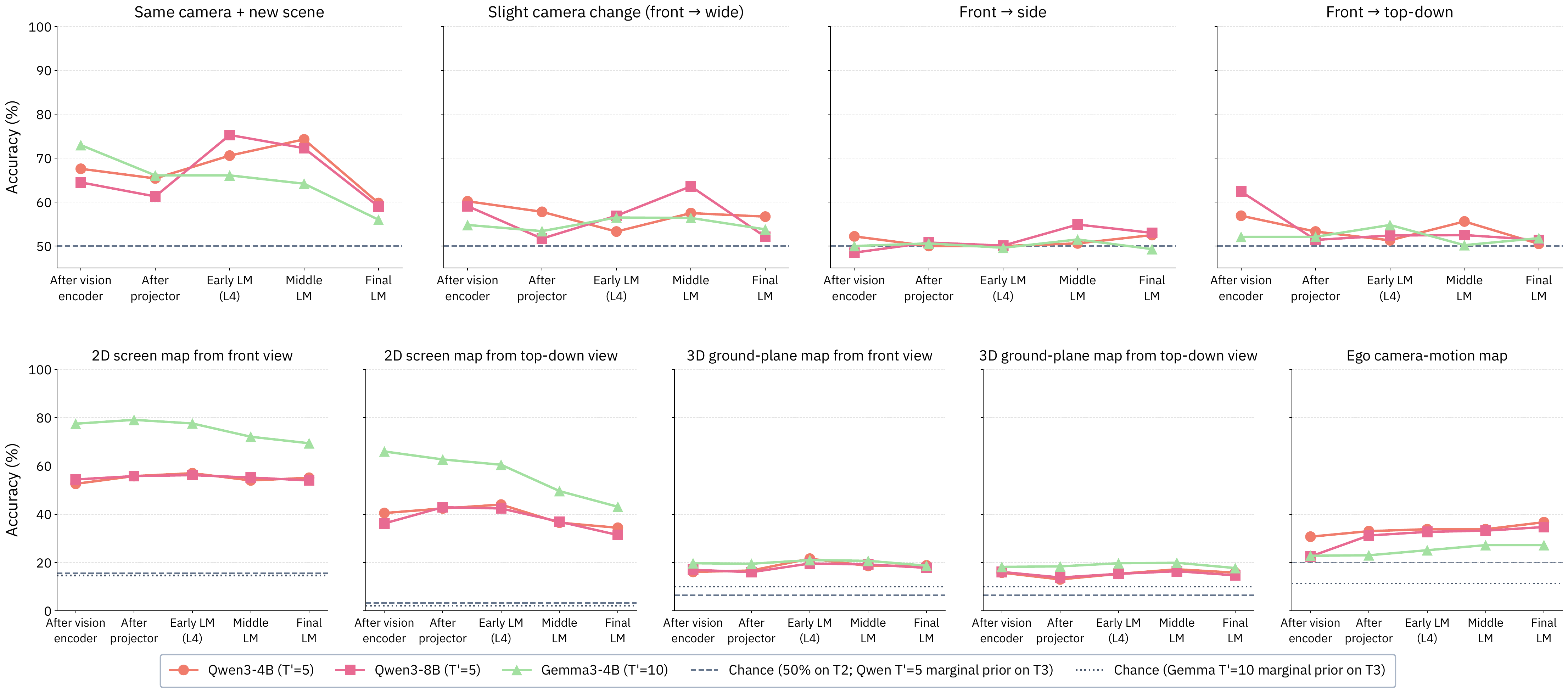}
  \caption{\textbf{Probe accuracy across model depth} (two-layer MLP probes).
  Top: trajectory matching (Probe~1). Bottom: map construction (Probe~2),
  with each model's training-prior baseline shown as a horizontal line.}
  \label{fig:app_layersweep}
\end{figure}

Does 3D information emerge deeper in the
model? \cref{fig:app_layersweep} repeats both probes with two-layer MLPs on
features from five positions in each VLM: the last vision-encoder block,
the projector output used above, and early (layer~4), middle, and final
language-model layers. The choice of layer changes probe success little.
Trajectory matching across large viewpoint changes stays near chance at
every depth, and the 3D ground-plane map peaks at only 19.6-21.6\% in the
early language-model layers, compared with 16.0-19.5\% at the projector
output, far below the 2D screen map. Language-model processing therefore
does not make 3D motion accessible. This agrees with prior work: SeeSE3
\cite{chen2026seese3} found that vision features expose 3D structure only
to dedicated adapters and only for camera motion in static scenes, leaving
the motion of entities in dynamic scenes open; our results suggest that
such motion remains hard to decode from vision-model latents.

\subsection{Stronger probes}
\label{app:probe_strong}
Is the 3D result an artifact of a weak probe? We evaluate nine probe
variants from four families on all five depth positions of each VLM,
selecting depth and hyperparameters on inner validation folds:
(a)~the reference two-layer MLP, on mean-pooled or full-token features;
(b)~larger three-layer residual MLPs (up to 18M parameters);
(c)~camera-conditioned MLPs, which receive a camera-ID embedding alone or
together with features warped to a bird's-eye view by the ground-plane
homography; and (d)~multi-query cross-attention decoders over the unpooled
visual tokens, with and without camera conditioning, tuned over a 36-point
grid. Every probe is also trained on three selectivity controls
\cite{hewitt2019control}: an untrained copy of the network, labels shuffled
within each camera, and Gaussian noise inputs.

\begin{figure}[H]
  \centering
  \includegraphics[width=\textwidth]{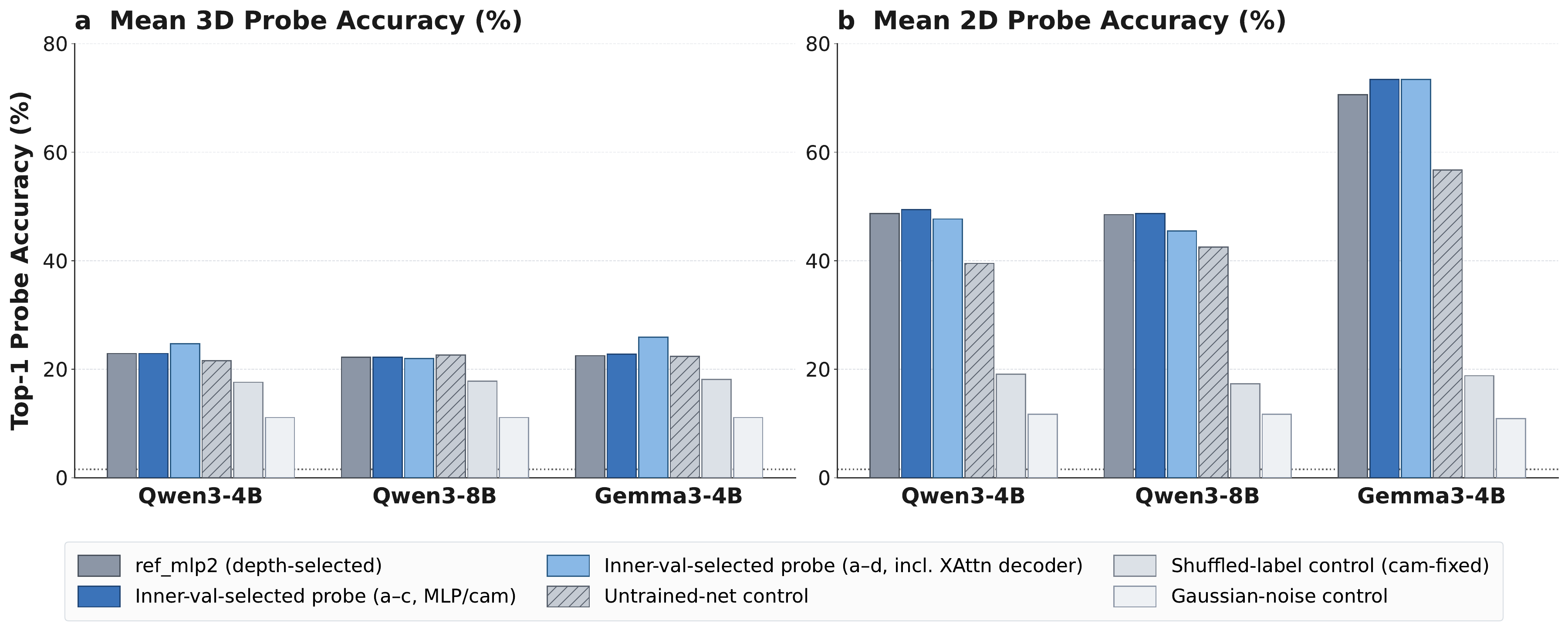}
  \caption{\textbf{Stronger probes with selectivity controls.} Mean accuracy
  on the three 3D maps (left) and two 2D maps (right) for the reference
  MLP, the best probe selected on inner validation (without and with
  cross-attention decoders), and the control conditions.}
  \label{fig:app_probe_strong}
\end{figure}

\cref{fig:app_probe_strong} summarizes the result. The best probe for each
model reaches 22.0-25.9\% on the 3D ground-plane and camera maps,
within 3.4 points of the reference MLP, and exceeds the same probe on an
untrained network by at most 3.3 points. On 2D screen maps, the best
probes reach 45.5-73.4\% and exceed the untrained network by up to 16.7
points. Camera-conditioned probes match the other MLPs on 2D but do not
improve 3D accuracy (15.6-20.5\%), even though they are told which camera
recorded each video. Stronger probes therefore do not change the
conclusion of \cref{sec:probe}: within the probes we tested, 3D trajectory
information is much harder to decode than 2D, camera-level information.

\clearpage
\section{\method implementation details}
\label{app:arch}
\subsection{Skills}
\label{app:skills}

\subsubsection{Shared preprocessing}
GroundingDINO \cite{liu2024groundingdino} localizes people on six frames,
prompted by the question and, when present, by a red marker box around the
subject. ViTPose++ \cite{xu2023vitposeplus} filters detections by keypoint
confidence, and SAM~2.1 \cite{ravi2025sam2} produces masks and shirt
colors used to name people consistently (``Person~A'', ``Person~B'').

\subsubsection{Skill 1: ground-plane motion (\texttt{subject\_ego})}
CoTracker3 \cite{karaev2024cotracker3} tracks the subject and ViTPose++
locates feet and hips, while dense VGGT-1B \cite{wang2025vggt} estimates
per-frame cameras and the ground plane. Rays through the foot and hip
keypoints are intersected with the ground, and a two-layer Transformer
probe (Skill1Probe) converts the result into a path on an $8{\times}8$ grid
in the subject's own frame, with row~0 aligned to the direction of first
movement. Facing direction comes from Orient Anything \cite{wang2025orient}
on the SAM~2.1 crop, falling back to the trajectory heading when the
orientation estimate is unreliable.

\subsubsection{Skill 2: image-plane motion (\texttt{subject\_screen})}
Each person, counted from GroundingDINO and ViTPose++ detections and named
by shirt color, is tracked with CoTracker3, and the center of their box is
mapped to an $8{\times}8$ screen grid (row~0 = top of the image). A metric
scale estimate with a VGGT depth fallback adds the subject's depth. The
scale is clamped to a range that depends on the domain (people \vs
vehicles; \cref{app:arch}). This skill requires no training.

\subsubsection{Skill 3: camera ego-motion (\texttt{camera\_ego})}
VGGT-1B cameras are expressed in a gravity-aligned frame anchored at the
first camera, after correcting sagittal tilt. A second two-layer
Transformer probe (Skill3CamProbe) maps the relative poses to the camera's
path on an $8{\times}8$ grid in its initial facing frame, together with
unwrapped yaw, guarded pitch, translation, and zoom. Metric scale comes
from a camera-height prior on the fitted ground plane.

\subsubsection{Training data sources}
Real training video comes from ARKitScenes (handheld scans with LiDAR/VIO
poses), Ego-Exo4D and EgoHumans (Aria SLAM \cite{engel2023aria} and
multi-camera 3D), CMU Panoptic (dome multi-camera triangulation), and
web videos with calibrated pseudo-labels. Synthetic video is rendered with the \bench pipeline in 20
training scenes with 98 avatars, with both fixed multi-view and egocentric
cameras and moving cameras. The Map-Maker uses no oracle components or
ground truth at test time.

\subsection{Map text}
\label{app:sec8}
The renderer produces, for example:
\begin{quote}\small\ttfamily
Person B [own-frame 8x8, row 0 = direction of first movement, 0.50 m/cell]:
cells t0.00s(4,4) -> t0.40s(3,4) -> t2.00s(2,4) -> t2.40s(2,5) ->
t2.80s(1,5) -> t4.00s(0,5); net 1.8 m forward, 0.7 m right; body heading:
ahead-left (t0.00s) -> ahead-right (t4.00s) -> ahead (t4.40s); net turn 62
deg right, largest deviation 116 deg.\\[3pt]
Person B [screen 8x8, row 0 = top]: cells t0.00s(5,7) -> t0.80s(4,6) ->
... -> t4.40s(5,5); net 2 cells left; depth z=5.4m -> 6.0m.\\[3pt]
Camera [own-frame 8x8, row 0 = initial facing, 1.00 m/cell]: ... net 3.6 m
forward, 0.2 m right; turns: left 45 deg; pitch: level -> down; zoom: in
(t4.01s).
\end{quote}
One line is written per tracked person.

\subsection{Domain-specific motion priors}
\label{app:sec9}
People and vehicles move at very
different speeds, so \method exposes a few domain hyperparameters for depth
and motion. The metric scale is anchored to a person's height (1.70\,m) for
human subjects and to the camera's height above the road (1.60\,m) for
vehicle-mounted cameras. The scale is clamped to $[0.15, 15]$ for
walking-speed scenes and $[0.15, 40]$ for driving, and the per-step
displacement is capped at 1.8\,m for people and 15\,m for vehicles. These
values are set once per deployment domain by comparing map scale with
ground truth on a small calibration sample from that domain, not by tuning
downstream QA accuracy; for driving, the unclamped first-frame depth matched
ground truth with a median ratio of 0.998.

\subsection{Map accuracy}
\label{app:sec10}
\cref{tab:s2_mapmaker_r3_accuracy} reports
per-skill map accuracy against ground truth on a held-out test split.
WHAM \cite{shin2024wham} and TRAM \cite{wang2024tram} were evaluated as
alternatives for Skill~1 but are not used.

\begin{table}[H]
\centering
\caption{\textbf{Per-skill map accuracy against ground truth} on a held-out test split ($N=3{,}357$ clips across five domains). Bold rows are the configuration used by \method; gray rows are an alternative not used.}
\label{tab:s2_mapmaker_r3_accuracy}
\footnotesize
\setlength{\tabcolsep}{5.2pt}
\renewcommand{\arraystretch}{1.12}
\begin{adjustbox}{max width=\linewidth}
\begin{tabular}{llrrrrrrr}
\toprule
\textbf{Skill \& Component Toolkit} & \textbf{Metric vs.\ 3D/2D GT (used configuration in bold)} & \textbf{\texttt{calib}} ($774$) & \textbf{\texttt{calibv}} ($765$) & \textbf{\texttt{calibm}} ($232$) & \textbf{\texttt{calibm2}} ($200$) & \textbf{\texttt{calibsyn}} ($1386$) & \textbf{\texttt{ALL}} ($3357$) & \textbf{\texttt{Common}} ($2656$) \\
\midrule
\textbf{Skill 1 (\texttt{subject\_ego})} & VQA Composite Acc (\%) -- \texttt{M2 [zero-train]} & 73.5 & 69.2 & 48.3 & 57.2 & 84.0 & 74.1 & 75.4 \\
CoTracker3 + ViTPose++ & \textbf{VQA Composite Acc (\%) -- \texttt{M2+M1 [Skill1Probe]}} & \textbf{76.8} & \textbf{72.7} & \textbf{53.2} & \textbf{59.1} & \textbf{87.2} & \textbf{77.4} & \textbf{78.8} \\
foot/hip rays + Dense VGGT-1B & \textbf{BEV $8\times8$ Within-1 Cell (\%) -- \texttt{M2+M1 [Skill1Probe]}} & \textbf{82.2} & \textbf{80.6} & \textbf{58.4} & \textbf{62.5} & \textbf{93.8} & \textbf{83.7} & \textbf{84.7} \\
ground (\texttt{Skill1Probe}) & \textbf{Turn Direction Acc (\%) -- \texttt{M2+M1 [Skill1Probe]}} & \textbf{79.4} & \textbf{76.4} & \textbf{45.4} & \textbf{55.0} & \textbf{87.7} & \textbf{78.3} & \textbf{79.7} \\
 & \textbf{Move vs.\ Stationary Acc (\%) -- \texttt{M2+M1 [Skill1Probe]}} & \textbf{88.9} & \textbf{84.5} & \textbf{91.6} & \textbf{86.0} & \textbf{96.1} & \textbf{90.8} & \textbf{91.9} \\
 & \textbf{Procrustes PA-RMSE Median (m) $\downarrow$ -- \texttt{M2+M1 [Skill1Probe]}} & \textbf{0.109m} & \textbf{0.127m} & \textbf{0.554m} & \textbf{0.384m} & \textbf{0.244m} & \textbf{0.222m} & \textbf{0.228m} \\
\textcolor{GapGray}{\textit{(Alt.\ not in \texttt{r3}: WHAM/TRAM)}} & \textcolor{GapGray}{VQA Composite Acc (\%) -- \texttt{M2+WHAM/TRAM [probe]} (alternative, not used)} & 75.3 & 79.2 & 57.6 & 67.2 & 90.3 & 80.6 & 81.7 \\
 & \textcolor{GapGray}{BEV $8\times8$ Within-1 Cell (\%) -- \texttt{M2+WHAM/TRAM [probe]} (alternative, not used)} & 80.7 & 87.0 & 65.0 & 72.9 & 96.7 & 87.1 & 88.0 \\
 & \textcolor{GapGray}{Procrustes PA-RMSE Median (m) $\downarrow$ -- \texttt{M2+WHAM/TRAM [probe]} (alternative, not used)} & 0.112m & 0.105m & 0.438m & 0.327m & 0.182m & 0.166m & 0.171m \\
\midrule
\textbf{Skill 2 (\texttt{screen})} & Screen $8\times8$ Within-1 Cell (\%) -- \texttt{2D Box-Center [zero-train]} & 77.0 & 71.9 & 94.7 & 95.3 & 99.1 & 87.2 & --- \\
GDINO + ViTPose++ & \textbf{Screen $8\times8$ Within-1 Cell (\%) -- \texttt{M2 CoTracker3 [zero-train]}} & \textbf{78.0} & \textbf{75.1} & \textbf{94.4} & \textbf{95.5} & \textbf{99.1} & \textbf{88.2} & --- \\
+ SAM~2.1 + CoTracker3 & \textbf{Screen $8\times8$ Within-1 Cell (\%) -- \texttt{M2 CoTracker3 [probe]}} & \textbf{78.5} & \textbf{78.2} & \textbf{95.4} & \textbf{96.6} & \textbf{99.5} & \textbf{89.3} & --- \\
 & \textbf{Screen $8\times8$ Exact Top-1 Cell (\%) -- \texttt{M2 CoTracker3 [zero-train]}} & \textbf{60.8} & \textbf{53.9} & \textbf{77.1} & \textbf{81.6} & \textbf{84.3} & \textbf{71.2} & --- \\
 & \textbf{8-Way Net Screen Direction Acc (\%) -- \texttt{M2 CoTracker3 [probe]}} & \textbf{82.2} & \textbf{72.0} & \textbf{78.9} & \textbf{83.5} & \textbf{92.8} & \textbf{84.0} & --- \\
\midrule
\textbf{Skill 3 (\texttt{camera\_ego})} & All-4 Camera Primitives Exact (\%) -- \texttt{M1 Dense VGGT [zero-train]} & 99.7 & 72.2 & 79.3 & 90.0 & 67.3 & 78.0 & --- \\
Dense VGGT-1B + \texttt{UP0} & \textbf{All-4 Camera Primitives Exact (\%) -- \texttt{M1 + Skill3CamProbe}} & \textbf{100.0} & \textbf{86.1} & \textbf{72.0} & \textbf{79.0} & \textbf{93.1} & \textbf{90.8} & --- \\
+ \texttt{Skill3CamProbe} & \textbf{Camera Pan Direction Acc (\%) -- \texttt{M1 + Skill3CamProbe}} & \textbf{100.0} & \textbf{92.3} & \textbf{95.7} & \textbf{100.0} & \textbf{95.2} & \textbf{96.0} & --- \\
+ Unwrapped Yaw & \textbf{Camera Tilt Direction Acc (\%) -- \texttt{M1 + Skill3CamProbe}} & \textbf{100.0} & \textbf{94.2} & \textbf{93.5} & \textbf{99.0} & \textbf{98.5} & \textbf{97.6} & --- \\
 & \textbf{Camera Translation Move Acc (\%) -- \texttt{M1 + Skill3CamProbe}} & \textbf{100.0} & \textbf{96.9} & \textbf{78.9} & \textbf{83.0} & \textbf{99.1} & \textbf{96.4} & --- \\
 & \textbf{Camera Zoom Acc (\%) -- \texttt{M1 + Skill3CamProbe}} & \textbf{100.0} & \textbf{99.2} & \textbf{100.0} & \textbf{95.5} & \textbf{100.0} & \textbf{99.6} & --- \\
 & \textbf{Camera Own-Frame $8\times8$ Within-1 (\%) -- \texttt{M1 + Skill3CamProbe}} & \textbf{100.0} & \textbf{98.7} & \textbf{85.3} & \textbf{90.9} & \textbf{99.7} & \textbf{98.0} & --- \\
 & \textbf{Camera Yaw MAE ($^\circ$) $\downarrow$ -- \texttt{M1 + Skill3CamProbe}} & \textbf{$0.05^\circ$} & \textbf{$1.19^\circ$} & \textbf{$0.92^\circ$} & \textbf{$0.50^\circ$} & \textbf{$0.45^\circ$} & \textbf{$0.56^\circ$} & --- \\
 & \textbf{Camera Pitch MAE ($^\circ$) $\downarrow$ -- \texttt{M1 + Skill3CamProbe}} & \textbf{$0.03^\circ$} & \textbf{$0.69^\circ$} & \textbf{$0.62^\circ$} & \textbf{$0.25^\circ$} & \textbf{$0.20^\circ$} & \textbf{$0.31^\circ$} & --- \\
\bottomrule
\end{tabular}
\end{adjustbox}
\end{table}

\subsection{Benchmark and training data}
\label{app:sec11}

\begin{table*}[h]
\centering
\small
\caption{\textbf{\bench-bench and the \bench-data subsets} used for LoRA
finetuning and for training the \method probes.}
\label{tab:training_data_summary}
\begin{adjustbox}{max width=\textwidth}
\begin{tabular}{l cc cc cc}
\toprule
 & \multicolumn{2}{c}{\bench-bench}
 & \multicolumn{2}{c}{LoRA finetuning subset}
 & \multicolumn{2}{c}{\method probe subset} \\
\cmidrule(lr){2-3}\cmidrule(lr){4-5}\cmidrule(lr){6-7}
 & Synthetic & Real & Synthetic & Real & Synthetic & Real \\
\midrule
Unique videos & 4,606 & 1,549 & 6,820 & 11,044 & 4,893 & 5,901 \\
QA items (train / val) & 11,538 & 460 & 2,295 / 228 & 3,395 / 324 & -- & -- \\
\quad of which map-annotated & -- & -- & 1,929 / 192 & 3,270 / 311 & -- & -- \\
Trajectories / real recordings & 100 & 90 takes & 329 & 3,209 & 193 & 349 \\
Environments & 5 scenes & 12 settings & 20 scenes & 1,047 & 20 scenes & 62 \\
People & 2 avatars & 49 participants & 98 avatars & 134 participants & 100 avatars & 116 participants \\
Cameras per scene & 7 (5 exo + 2 ego) & 5--6 (4--5 exo + 1 ego) & 1--8 & 1--16 & 1--8 & 4--16 \\
Clutter variants & 1--5 & -- & 2 & -- & 2 & -- \\
Clip length & 5.0\,s & 5.0\,s & 5.0\,s & 4.0--10.0\,s & 5.0\,s & 4.0--10.0\,s \\
Frame rate & 30 fps & 30 fps & 30 fps & 7.5--30 fps & 30 fps & 7.5--30 fps \\
Resolution & $512{\times}512$ & $1280{\times}720$ / $720{\times}720$ & $512{\times}512$ & 252--796\,px & $512{\times}512$ & 252--796\,px \\
\midrule
\multicolumn{7}{l}{\textit{Real videos by source}} \\
\quad Ego-Exo4D & -- & 1,549 & -- & 3,195 & -- & 1,139 \\
\quad CMU Panoptic & -- & -- & -- & 1,847 & -- & 2,393 \\
\quad ARKitScenes & -- & -- & -- & 3,896 & -- & -- \\
\quad EgoHumans & -- & -- & -- & 684 & -- & 1,416 \\
\quad In-the-wild (ViCaS, MeViS, DanceTrack) & -- & -- & -- & 1,422 & -- & -- \\
\quad Virtual handheld re-renders & -- & -- & -- & -- & -- & 953 \\
\bottomrule
\end{tabular}
\end{adjustbox}
\end{table*}

\cref{tab:training_data_summary} summarizes \bench-bench and the two
subsets of \bench-data used for training. The LoRA adapter of the answering
VLM is trained on 5,690 multiple-choice question-answer items (2,295
synthetic and 3,395 real; 5,199 map-annotated) from 16,296 videos and
validated on 552 items from 1,568 videos. The \method Skill~1 and Skill~3
probes are trained on 10,794 videos (4,893 synthetic and 5,901 real); the
Skill~3 probe uses 5,041 of these clips (4,789 training, 252 validation).
The two subsets share 1,922 videos (594 synthetic, 1,328 real).

\paragraph{Real videos.} The probe subset includes 953 virtual pan, tilt,
and zoom re-renders of real exocentric clips, which are used only for probe
training. Real recordings are Ego-Exo4D takes, CMU Panoptic and EgoHumans
sequences, ARKitScenes scans, and in-the-wild source clips; the LoRA subset
contains 476, 27, 26, 1,589, and 1,091 of these, respectively. Environments
count Ego-Exo4D physical settings (65 for LoRA, 55 for the probes),
EgoHumans scenes (6), the CMU Panoptic studio (1), and, for the LoRA subset
only, 975 ARKitScenes venues from 1,589 scans. Participant counts include
only labelled Ego-Exo4D participants; another 22 LoRA takes and 19 probe
takes have no participant labels, and CMU Panoptic, EgoHumans, and
ARKitScenes provide no participant identities. Clip length, frame rate, and
resolution exclude the in-the-wild clips, which are subsampled to at most 32
frames (1.1--62.0\,s, 0.5--8 fps, long side 448\,px; median 8.3\,s).

\paragraph{Benchmark.} \bench-bench real videos are unique (take, camera,
5\,s window) cuts; its 460 items use 2,300 clip files. Five benchmark takes
have no participant labels and are not included in the participant count.

\paragraph{Separation from training data.} All synthetic benchmark and
training trajectories were generated independently, and the benchmark shares
no videos or scenes with the training data. Real benchmark takes share no
take, session, capture, participant, or physical setting with training takes.

\begin{figure}[H]
  \centering
  \includegraphics[width=0.62\textwidth]{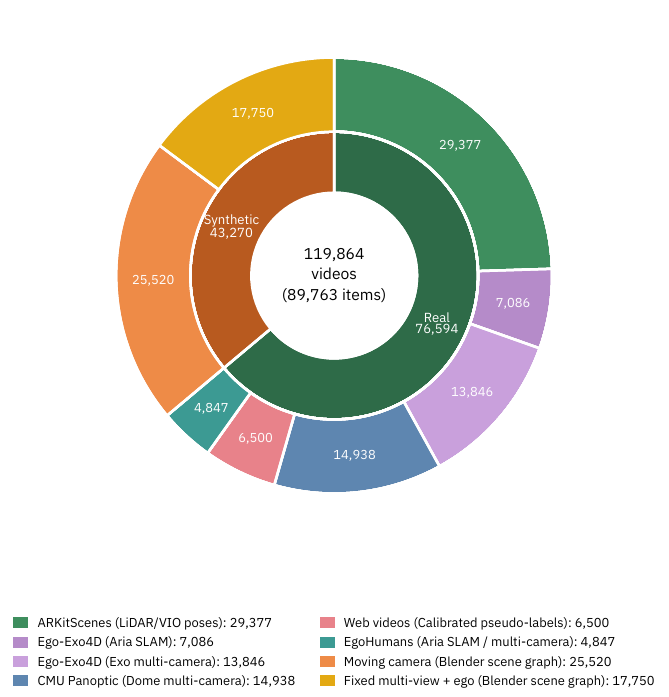}
  \caption{\textbf{Composition of \bench-data} by source (inner ring:
  real \vs synthetic; outer ring: source and type of ground truth).}
  \label{fig:app_train_composition}
\end{figure}

\paragraph{Full \bench-data.} \cref{fig:app_train_composition} shows the full composition of
\bench-data: 119,864 videos with 89,763 question-answer items, of which
76,594 videos are real and 43,270 synthetic. All videos except 6,500 web
videos with calibrated pseudo-labels have exact ground-truth motion from
LiDAR/VIO poses, Aria SLAM, multi-camera reconstruction, or the Blender
scene graph. The finetuning set above is a subsample of it.

\clearpage
\section{Evaluation details}
\label{app:eval}

\subsection{Frames}
\label{app:sec12}
Frames are sampled uniformly from each video. Single-
and two-video questions use 12 frames per video for every model. On
questions with three or more videos (the five-video \bench \VV and four-video
\TV items), GPU memory limits reduced the Gemma models and InternVL3-8B to 6
frames per video; Qwen, Gemini, and the motion-specialized models use 12.
Because vanilla, map, finetuned, and oracle settings are frame-matched for
each model, comparisons between settings are balanced, although absolute
accuracy across models is not frame-matched on those items. Videos with
fewer frames than requested repeat their last frame, and missing media
aborts a run.

\subsection{Resolution}
\label{app:sec13}
Each model has a pixel budget for single-video
inputs and a smaller one for multi-video inputs, scaled down further as the
number of videos grows (\eg $364^2$ and $308^2$ for Qwen3-VL-4B, $336^2$ and
$280^2$ for Qwen3-VL-8B, and a fixed $448^2$ for InternVL3-8B).

\subsection{Decoding}
\label{app:sec14}
Open models answer in a single deterministic forward
pass, with the prefix \verb|{"answer": "| appended. Each option is scored
by the maximum logit over its letter tokens, and the highest-scoring option
is chosen; exact ties (about 4\% of predictions in \cref{tab:t5_further_finetuning})
go to the earliest option, and breaking them at random changes any cell by
at most 0.4 points. Proprietary models (Gemini, GPT, and Claude) receive 12
frames per video as images of at most $336^2$ pixels, at temperature~0. Their responses
are parsed for an option letter, and unparseable or abstaining answers are
scored as wrong.

\subsection{Settings}
\label{app:sec15}
Vanilla, map, finetuned, and oracle settings use the
same frame-loading function, frame counts, and pixel budgets for each
model; only the prompt text differs.

\clearpage
\section{Additional experiments}
\label{app:extra}

\subsection{Motion-agnostic benchmark performance with \method}
\label{app:agnostic}

Do maps hurt questions that do not need them? \cref{tab:s4_motion_agnostic}
evaluates \method on benchmarks and categories that mainly test action
recognition, temporal order, or appearance rather than kinematic motion.
Changes are small and mixed (at most a few points in either direction),
with no significant gains and five small significant drops. Maps therefore
change little on these benchmarks.

\begin{table}[H]
\centering
\footnotesize
\caption{\textbf{Zero-shot \method maps on motion-agnostic benchmarks.} Vanilla accuracy (\%) and change with maps (points). Gray: degenerate predictions.}
\label{tab:s4_motion_agnostic}
\begin{adjustbox}{max width=\linewidth}
\begin{tabular}{llccccc}
\toprule
 & & \multicolumn{2}{c}{\textbf{EgoExoBench}} & \textbf{TempCompass} & \textbf{MotionBench} & \textbf{TOMATO} \\
\cmidrule(lr){3-4} \cmidrule(lr){5-5} \cmidrule(lr){6-6} \cmidrule(lr){7-7}
\textbf{Model} & \textbf{Setting} & \textbf{Match+VT} & \textbf{Temporal} & \textbf{Non-Dir/Speed} & \textbf{Non-Camera} & \textbf{Non-Dir/Rot} \\
 & & ($n=4{,}357$) & ($n=300$) & ($n=300$) & ($n=300$) & ($n=795$) \\
\midrule
\multirow{2}{*}{Qwen2.5-7B} & Vanilla (\%) & \textcolor{GapGray}{27.2} & 29.0 & 72.7 & 49.3 & 30.2 \\
 & + Map ($\Delta$ pp) & \textcolor{GapGray}{$-$0.8} & $-$1.0 & $-$1.0 & \textcolor{MapGreen}{+1.3} & $-$0.4 \\
\midrule
\multirow{2}{*}{Qwen3-8B} & Vanilla (\%) & 36.5 & 33.0 & 74.0 & 53.3 & 34.5 \\
 & + Map ($\Delta$ pp) & $-$2.0 & \textcolor{MapGreen}{+0.3} & $-$0.7 & \textcolor{MapGreen}{+0.7} & \textcolor{MapGreen}{+0.8} \\
\midrule
\multirow{2}{*}{Qwen3-4B} & Vanilla (\%) & 33.2 & 29.3 & 70.7 & 51.7 & 31.8 \\
 & + Map ($\Delta$ pp) & $-$1.9 & \textcolor{MapGreen}{+1.3} & $-$0.3 & \textcolor{MapGreen}{+2.0} & $-$0.9 \\
\midrule
\multirow{2}{*}{Gemma3-4B} & Vanilla (\%) & 26.5 & 23.0 & 55.7 & 45.0 & 26.3 \\
 & + Map ($\Delta$ pp) & \textcolor{MapGreen}{+0.1} & \textcolor{MapGreen}{+4.7} & 0.0 & \textcolor{MapGreen}{+1.3} & $-$2.0 \\
\midrule
\multirow{2}{*}{InternVL3-8B} & Vanilla (\%) & 29.3 & 30.0 & 69.3 & 56.0 & 38.2 \\
 & + Map ($\Delta$ pp) & $-$0.5 & $-$2.0 & \textcolor{MapGreen}{+0.3} & $-$3.7 & $-$2.6 \\
\midrule
\multirow{2}{*}{Gemma3-12B} & Vanilla (\%) & 28.3 & 33.7 & 65.0 & 44.3 & 28.1 \\
 & + Map ($\Delta$ pp) & $-$0.1 & $-$1.7 & 0.0 & \textcolor{MapGreen}{+0.7} & $-$4.3 \\
\midrule
\multirow{2}{*}{Gemma4-12B} & Vanilla (\%) & 31.5 & 32.0 & 70.3 & 55.7 & 29.3 \\
 & + Map ($\Delta$ pp) & $-$0.4 & \textcolor{MapGreen}{+1.0} & \textcolor{MapGreen}{+0.3} & $-$1.3 & $-$0.9 \\
\bottomrule
\end{tabular}
\end{adjustbox}
\end{table}

\subsection{Frame budget}
\label{app:frames}

\begin{figure}[H]
  \centering
  \includegraphics[width=\textwidth]{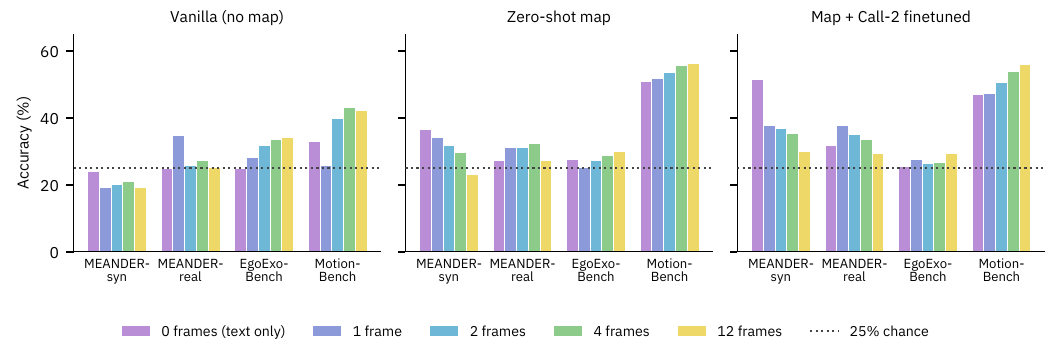}
  \caption{\textbf{Effect of the frame budget} on Qwen3-VL-4B without maps,
  with zero-shot maps, and with maps after finetuning.}
  \label{fig:app_frames}
\end{figure}

How many video frames should accompany the map? \cref{fig:app_frames}
varies the number of frames per video for Qwen3-VL-4B, from none (map text
only) to all 12. Without maps, accuracy on both \bench splits stays near
chance at every frame budget. With maps, \benchsyn accuracy is highest when frames
are \emph{removed} (36.7\% with text only \vs 23.0\% with 12 frames for
zero-shot maps; 51.6\% \vs 30.1\% after finetuning), suggesting that the
synthetic frames distract the model from the map. On MotionBench, more
frames help, since they provide motion cues the map does not contain.

\subsection{Robustness to clutter and camera motion}
\label{app:robust}

\begin{figure}[H]
  \centering
  \includegraphics[width=\textwidth]{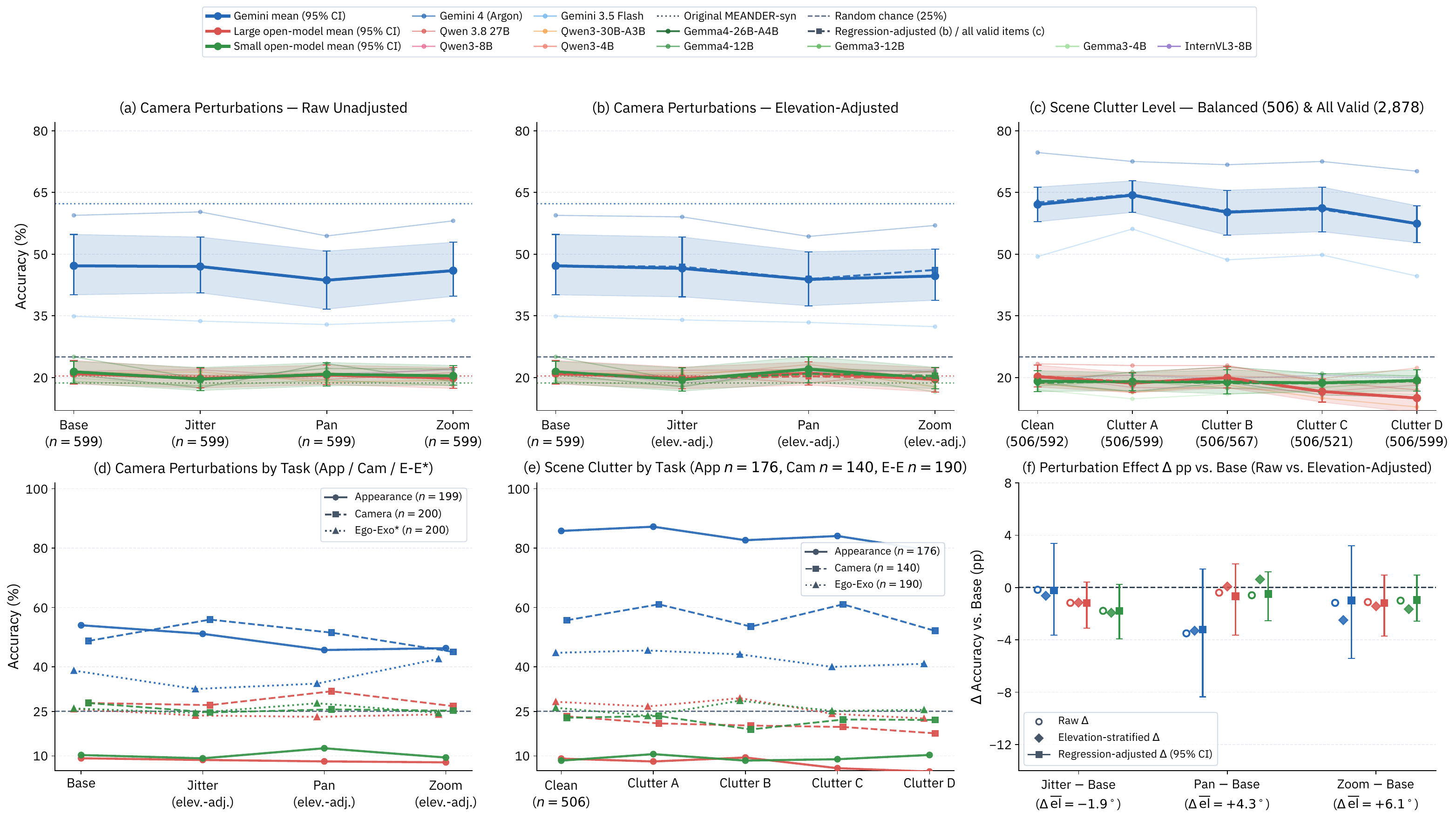}
  \caption{\textbf{VLM robustness to scene clutter and camera changes} on \bench-bench
  \VV. Accuracy across clutter levels and change under camera
  perturbations. Models that perform at chance or below do not show changes with varying clutter or camera changes.}
  \label{fig:app_robust}
\end{figure}

How do models react to scene clutter and to camera motion? We explore the subset of
\bench-bench \VV items with all clutter and camera change variants (jittering,
panning, or zooming cameras), where questions and answers were identical.
\cref{fig:app_robust} shows all Gemini, big, and small open source models evaluated in \cref{fig:t1}. All open models stay
near or below chance under every condition, so their flat curves reflect a
floor rather than robustness. For Gemini models, accuracy decreases
slightly with clutter (Gemini~4: 74.7\% clean \vs 70.2\% with dense crowds)
and with panning or zooming (up to $-5.1$ points for panning), while jitter
has no measurable effect. Perturbed cameras are placed at slightly
different viewpoints, so camera effects are adjusted for camera elevation
(\cref{fig:app_robust}).

\subsection{Oracle maps}
\label{app:oracle}

\begin{figure}[H]
  \centering
  \includegraphics[width=\textwidth]{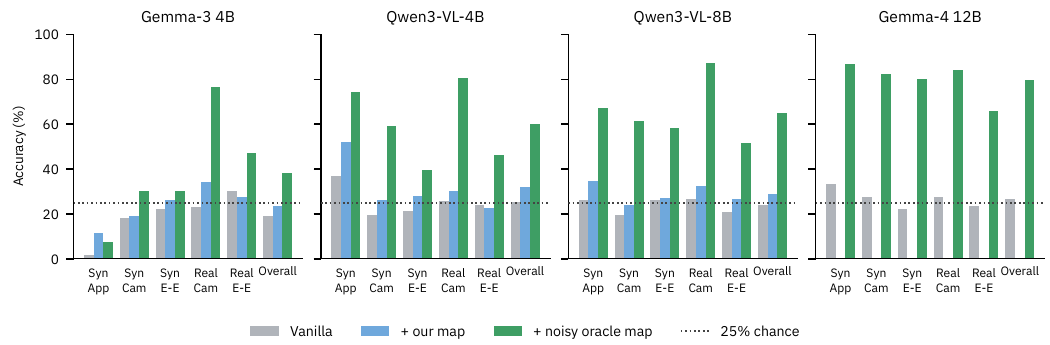}
  \caption{\textbf{Noisy oracle maps} ($\sigma=0.02$\,m) on \bench \VV (category-balanced subset), compared with no map and with our maps (not run for
  Gemma-4 12B).}
  \label{fig:app_oracle}
\end{figure}

How much would better perception help? \cref{fig:app_oracle} replaces our
maps with ground-truth 3D trajectories, rendered with the same skill
selection. To prevent the model from simply matching identical map strings,
every video's trajectory receives independent Gaussian noise
($\sigma=0.02$\,m), a random scale of up to 2\%, and a small random rotation,
so that no two map strings in an item are identical. These noisy oracle maps
raise overall accuracy on the category-balanced \VV subset to 38.3\%
(Gemma-3 4B), 59.9\% (Qwen3-VL-4B), 65.2\% (Qwen3-VL-8B), and 79.9\%
(Gemma-4 12B), compared with 23.7-31.8\% with our maps and 19.1-26.8\%
without maps.

Two conclusions follow. First, better perception would help every model
substantially. Second, given identical maps, the ceiling varies widely
across models. Weaker models are bottlenecked by language comprehension:
Gemma-3 4B gains only 8.5 points on \benchsyn even with near-perfect maps.
Stronger models that use text well have much more room to grow: Gemma-4 12B
reaches 83.2\% on \benchsyn and 75.0\% on \benchreal.

\subsection{Finetuning with and without maps}
\label{app:finetune_nomap}

\begin{figure}[H]
  \centering
  \includegraphics[width=\textwidth]{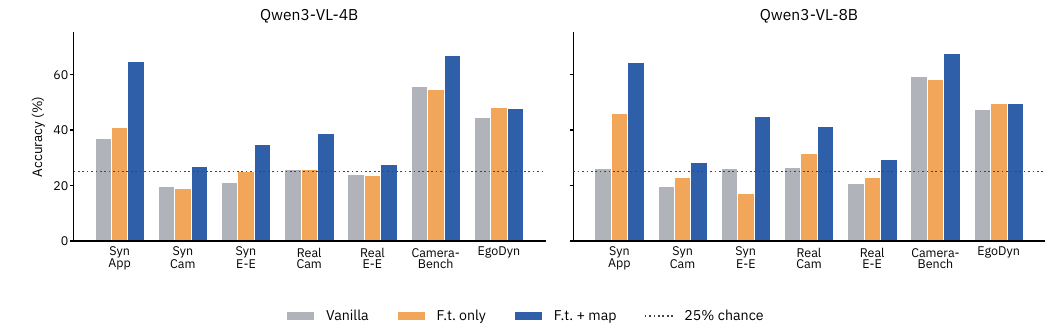}
  \caption{\textbf{Finetuning with and without maps} on identical training
  items, compared with the vanilla model.}
  \label{fig:app_finetune_nomap}
\end{figure}

Is the finetuning gain due to the maps, or to training on \bench-style
questions? \cref{fig:app_finetune_nomap} retrains the LoRA adapter on the
identical items, schedule, and hyperparameters, but without the map text.
Without maps, finetuning barely changes \benchreal (Qwen3-VL-8B: camera
26.5\% to 31.7\%, ego-exo 20.9\% to 23.0\%) or CameraBench (59.2\% to
58.4\%). With maps, the same finetuning reaches 41.3\% and 29.6\% on
\benchreal camera and ego-exo and 67.8\% on CameraBench (Qwen3-VL-4B: 38.7\%,
27.8\%, and 67.0\%). The improvement therefore comes from the maps and
finetuning combined. On \benchsyn appearance, finetuning without maps also
helps (26.1\% to 46.1\% for Qwen3-VL-8B), but finetuning with maps reaches
64.3\%; on \benchsyn ego-exo, finetuning without maps even lowers accuracy
(26.1\% to 17.0\%), while finetuning with maps raises it to 44.8\%.

\subsection{Maps vs. motion captions}
\label{app:caption}

\begin{figure}[H]
  \centering
  \includegraphics[width=\textwidth]{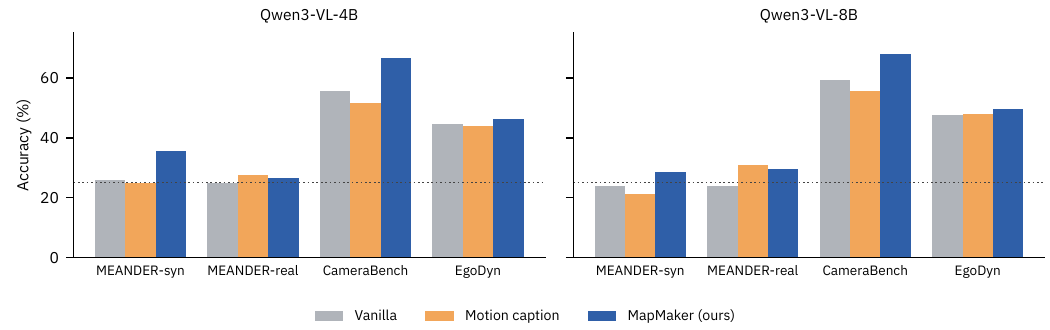}
  \caption{\textbf{\method maps \vs motion captions} (accuracy, \%).
  \benchsyn and \benchreal are pooled over their \VV splits.}
  \label{fig:app_caption}
\end{figure}

Could a free-form description of the video replace the map?
\cref{fig:app_caption} compares \method maps with a 512-token free-form
motion caption of each video, given to the VLM in place of the map.
Averaged over the four benchmarks, captions change accuracy by $-0.8$
(Qwen3-VL-4B) and +0.3 points (Qwen3-VL-8B), whereas \method maps add 5.9
and 5.3 points. Captions help on \benchreal (+2.6 and +7.2), but hurt on
CameraBench ($-4.1$ and $-3.5$) and slightly lower \benchsyn ($-1.0$ and
$-2.7$); maps improve \benchsyn by 4.7-9.5 points and CameraBench by
8.7-11.0. The structured, reference-frame-specific
language of the map, rather than additional description of the video, is
what helps the VLM reason about motion.

\subsection{Matching maps without a VLM}
\label{app:geometry}

\begin{figure}[H]
  \centering
  \includegraphics[width=\textwidth]{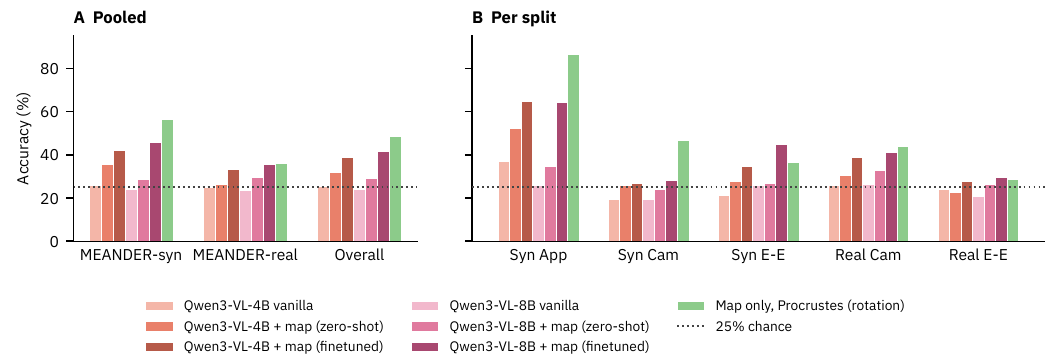}
  \caption{\textbf{Matching maps without a VLM} on \bench \VV: Procrustes
  matching of the maps alone, compared with Qwen3-VL models without maps,
  with zero-shot maps, and after finetuning with maps.}
  \label{fig:app_geometry}
\end{figure}

How much of the information in the maps do the VLMs use? We match each
option's map to the reference map directly, with no language model: both
ground-plane paths are anchored at their start, aligned by the best
in-plane rotation (and, in a second variant, also an isotropic scale), and
the option with the smallest mean point distance is chosen.
\cref{fig:app_geometry} compares the rotation-only rule with the Qwen3-VL
models reading the same maps. The rotation-only variant, selected on \benchsyn, reaches
56.5\% on \benchsyn, 36.2\% on \benchreal, and 48.4\% overall on the
category-balanced \VV subset; the variant that also fits scale reaches
44.0\% on \benchreal and 49.7\% overall. Map-only matching exceeds both
zero-shot and finetuned VLMs on \benchsyn (45.8\% and 42.2\% after
finetuning), so the maps contain more usable information than the VLMs
currently extract. On \benchsyn appearance, where the reference and correct
option share the camera, map-only matching reaches 86.5\%. Replacing our
Skill~1 subject paths with ground-truth paths raises map-only accuracy on
\benchsyn from 56.5\% to 84.5\%, so the subject's ground-plane path is the
main source of map error.

\subsection{VLMs with oracle maps vs. map-only matching}
\label{app:t7b}

\begin{figure}[H]
  \centering
  \includegraphics[width=\textwidth]{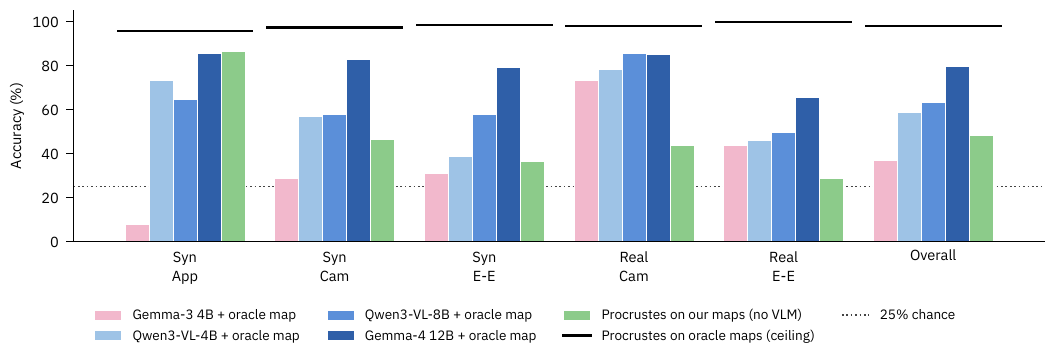}
  \caption{\textbf{VLMs with oracle maps \vs map-only matching} on \bench
  \VV (category-balanced subset). Bars: VLMs given noisy oracle maps, and
  Procrustes matching on our maps without a VLM. Black lines: Procrustes
  matching on the oracle maps (ceiling).}
  \label{fig:app_t7b}
\end{figure}

Map-only Procrustes matching beats the VLMs when both read our maps
(\cref{app:geometry}). Does that mean geometric matching is simply the
better reasoner? \cref{fig:app_t7b} compares it with VLMs given noisy oracle
maps (averaged over $\sigma=0.02$ and $0.05$\,m), on the category-balanced
\VV subset. With oracle maps, VLMs with enough language reasoning capacity
match or far exceed Procrustes on our maps (48.4\% overall): Qwen3-VL-4B
reaches 58.7\%, Qwen3-VL-8B 63.2\%, and Gemma-4 12B 79.7\%, while the weakest,
Gemma-3 4B, reaches 36.9\%. Procrustes matching on the oracle maps
themselves reaches 97.8\%, the ceiling for this task. Supplying better
geometric information therefore leaves substantial room for VLM motion
reasoning to improve, and the gap to the ceiling is largest for weaker
language models.

\subsection{Text vs. visual maps}
\label{app:visual_maps}

\begin{figure}[H]
  \centering
  \includegraphics[width=\textwidth]{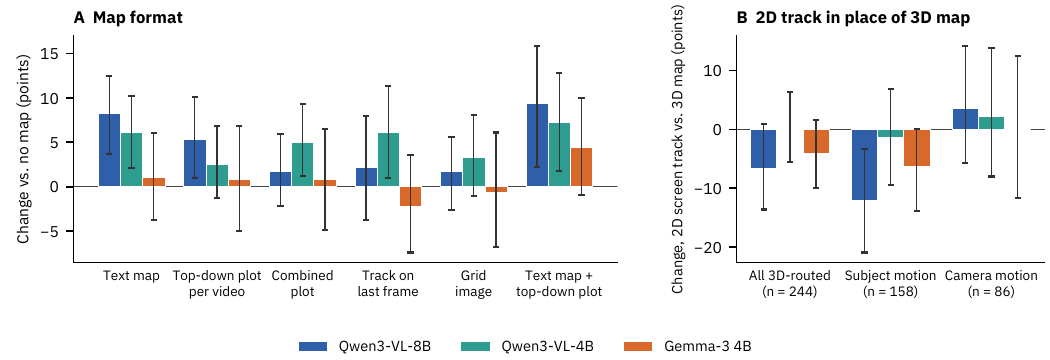}
  \caption{\textbf{Text \vs visual maps} (zero-shot; 95\% cluster-bootstrap
  intervals). \textbf{A}: change in accuracy over no map for each map
  format ($N=360$). \textbf{B}: change when the selected 3D map is replaced
  with the 2D screen track, on items routed to a 3D map.}
  \label{fig:app_visual_maps}
\end{figure}

Should the map be given to the VLM as text or as an image? This analysis
uses an earlier stratified subset of 360 \benchsyn items (40 per synthetic
category) and, for the 2D-versus-3D comparison, the 244 \VV items of an
earlier 999-item subset on which the selector chose a 3D map; absolute
accuracies are therefore not comparable with other tables, and we focus on
the changes. On these items, we render the same \method trajectories as the
text map, as a top-down path plot per video, as a combined plot of all
videos, as a 2D track drawn over each clip's last frame, as an image of the
$8{\times}8$ grid, or as the text map together with the top-down plot
(\cref{fig:app_visual_maps}A). No image-only format beats the text
map: for Qwen3-VL-8B, the text map adds 8.3 points over no map, while image
formats add 1.7-5.3 points, and two of them are significantly worse than
text. Giving both text and the top-down plot is numerically best for every
model (30.8\%, 33.3\%, and 28.6\% for Qwen3-VL-4B, Qwen3-VL-8B, and Gemma-3
4B), but only 1.1-3.3 points above text alone, which is not significant,
and it costs about 800 more input tokens. We therefore give maps as text.
On items where the selector chose a 3D map, replacing it with the 2D screen
track (\cref{fig:app_visual_maps}B) lowers Qwen3-VL-8B accuracy on subject-motion items by 12.0
points, supporting the choice of the ground-plane map there.

\subsection{Appearance shortcuts}
\label{app:shortcuts}

\begin{figure}[H]
  \centering
  \includegraphics[width=\textwidth]{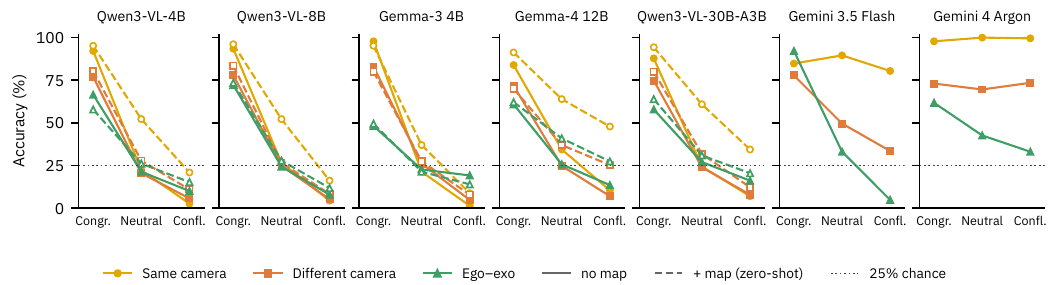}
  \caption{\textbf{Appearance shortcuts.} Accuracy when the correct option
  (congruent), no option (neutral), or one distractor (conflicting) is
  filmed in the query's environment, for three viewpoint changes. Solid:
  no map; dashed: zero-shot \method maps.}
  \label{fig:app_shortcuts}
\end{figure}

Do models match motion, or appearance? On 690 \benchsyn base items (230 each
for same-camera, different-camera, and ego--exo matching), we hold the query,
the trajectories, the cameras, and the answer letters fixed, and change only
which option is filmed in the query's environment: the correct option
(\emph{congruent}), none of them (\emph{neutral}), or one distractor
(\emph{conflicting}). \cref{fig:app_shortcuts} shows the result. Open models
are near chance in the neutral condition (21.3--28.3\%), rise to
72.2--81.2\% when the correct option shares the query's environment, and
collapse to 5.8--10.3\% when a distractor does, choosing that distractor on
71.2--81.7\% of items. Gemini~4 Argon is largely unaffected (77.5\%,
70.7\%, and 68.7\% across the three conditions), choosing the
same-environment distractor on only 14.6\% of items; Gemini 3.5 Flash falls
in between (84.9\%, 57.4\%, and 39.6\%). Zero-shot maps raise the open
models in the neutral and conflicting conditions (Gemma-4 12B: 28.3\% to
47.3\% and 10.3\% to 33.5\%), weakening but not removing the pull of the
same-environment distractor. Counterbalancing the answer options over all
four positions leaves these gaps unchanged.

\subsection{Temporal input ablation}
\label{app:temporal}

\begin{figure}[H]
  \centering
  \includegraphics[width=\textwidth]{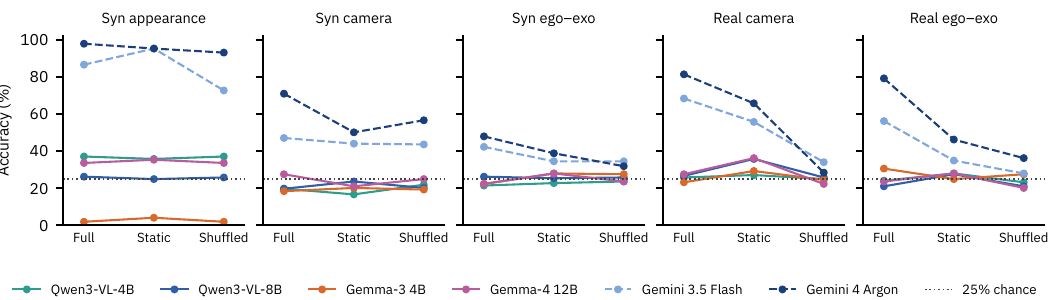}
  \caption{\textbf{Temporal input ablation.} \VV accuracy with the original
  frames (full), the middle frame repeated (static), and the original
  frames in random order (shuffled). Solid: open models; dashed: Gemini
  models.}
  \label{fig:app_temporal}
\end{figure}

Do models use the motion over time, or individual frames? We replace each
video's frames with its middle frame repeated (\emph{static}) or with the
same frames in a random order (\emph{shuffled}), keeping the number of images
and the prompt fixed, on the category-balanced \VV subset (\cref{fig:app_temporal}). The strongest model depends
on temporal order: on \benchreal, Gemini~4 Argon falls from 80.2\% to 55.9\%
with static frames and to 32.2\% with shuffled frames, and Gemini 3.5 Flash
shows the same pattern (62.2\%, 45.2\%, and 30.9\%). On \benchsyn, Gemini~4
Argon falls from 72.2\% to 61.3\% (static) and 60.4\% (shuffled). Open
models stay near chance in all three conditions on \benchreal (full
23.7--26.7\%, static 27.0--32.0\%, shuffled 21.1--25.9\%), consistent with
making little use of motion.

\subsection{Option order}
\label{app:option_order}

\begin{figure}[H]
  \centering
  \includegraphics[width=\textwidth]{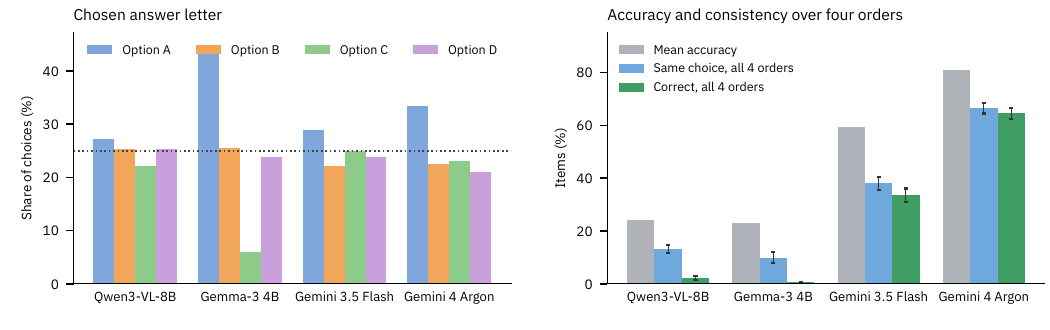}
  \caption{\textbf{Option-order sensitivity} over four cyclic rotations of
  the answer options. Left: share of each letter chosen. Right: mean
  accuracy, consistency across rotations, and accuracy on all four
  rotations.}
  \label{fig:app_option_order}
\end{figure}

Are the results driven by a preference for particular answer letters? We
re-evaluate the category-balanced subset under all four cyclic rotations of
the answer options (\cref{fig:app_option_order}). Mean accuracy changes by
at most 1.5 points across rotations for every model. The open models show a
letter preference (Gemma-3 4B chooses ``A'' on 44.9\% of items and ``C'' on
only 5.9\%), but removing its effect does not help them: they choose the
same candidate across all four rotations on only 9.9-13.2\% of items and
are correct on all four on at most 2.2\%, which is near chance. Strong
models are largely unaffected: Gemini~4 Argon chooses the same candidate on
66.6\% of items and is correct on all four rotations on 64.7\%.

\subsection{Map components}
\label{app:ablation}

\begin{figure}[H]
  \centering
  \includegraphics[width=0.8\textwidth]{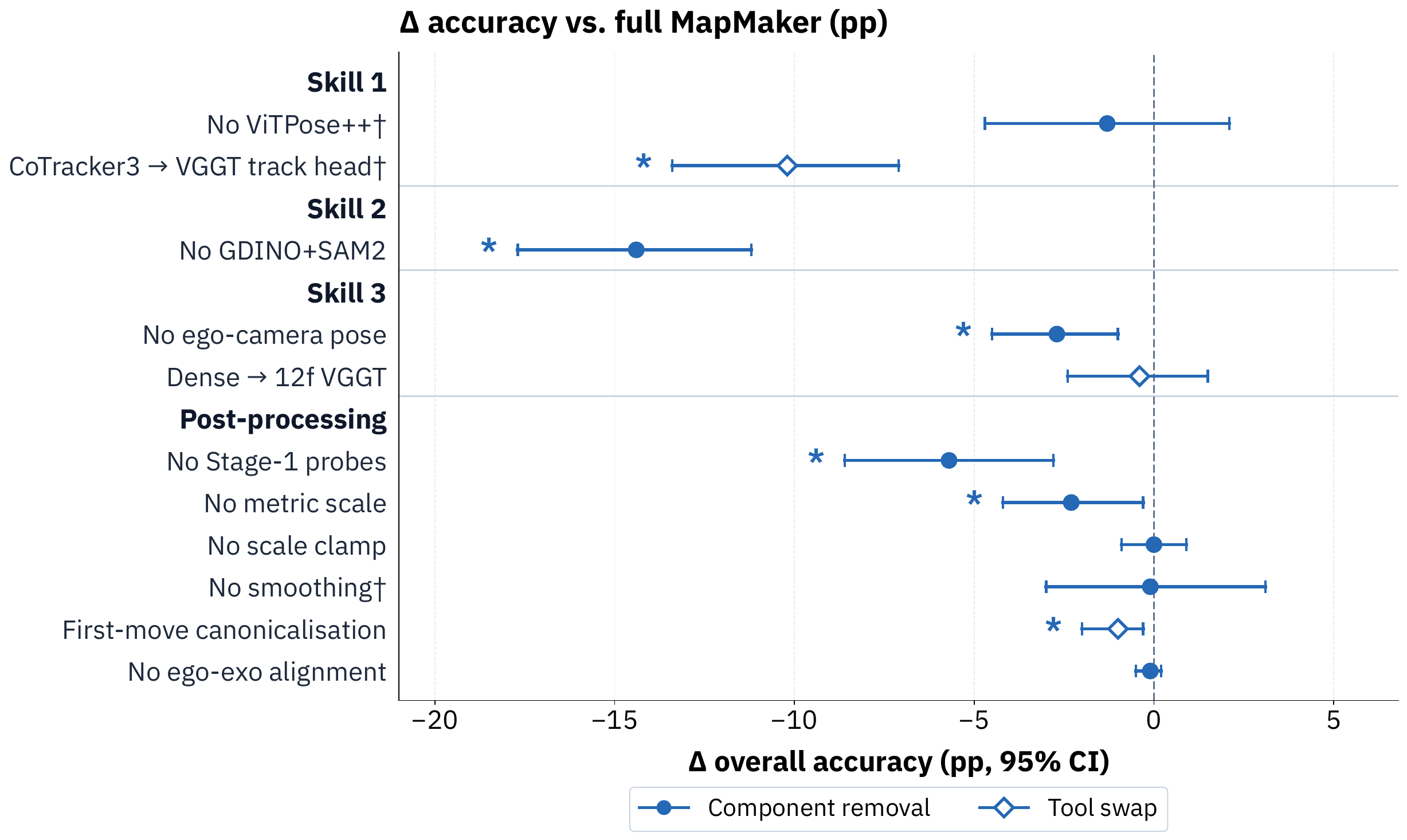}
  \caption{\textbf{Map component ablations.} Change in map-only matching
  accuracy on \bench \VV relative to the full \method (95\% intervals) when
  removing (filled) or swapping (open) one component.}
  \label{fig:app_ablation}
\end{figure}

Which parts of \method matter? \cref{fig:app_ablation} removes or swaps one
component at a time and measures the change in map-only matching accuracy
on the category-balanced \VV subset. Removing the subject detector
causes the largest drop ($-14.4$ points), replacing CoTracker3 with VGGT's
track head costs 10.2 points, removing the Stage-1 probes 5.7 points, and
removing metric scale 2.3 points. Removing ViTPose++, scale clamping, or
smoothing, or using 12 instead of all frames for VGGT, changes accuracy by
less than 2 points. A check with Qwen3-VL-8B reading the ablated maps on
the same items shows the largest effect again for removing the
detector ($-4.1$ points), while every other change is within 1.6 points.

\subsection{Runtime}
\label{app:runtime}

\begin{figure}[H]
  \centering
  \includegraphics[width=\textwidth]{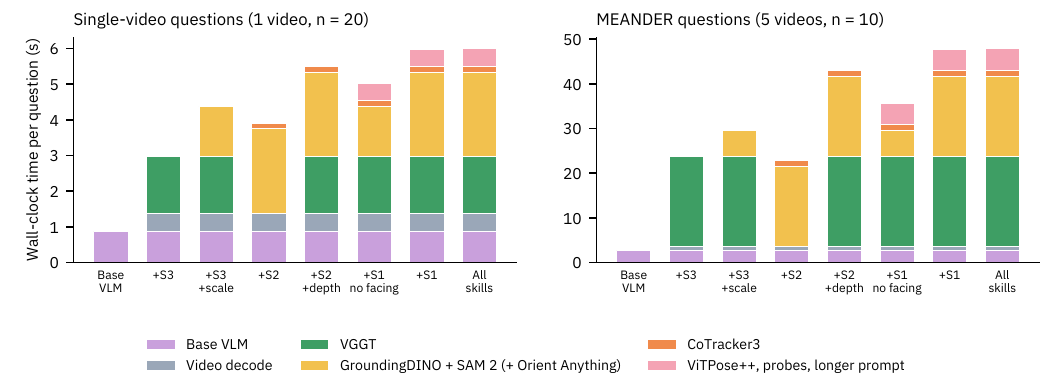}
  \caption{\textbf{Wall-clock time per question} for the base VLM
  (Qwen3-VL-8B) and with each \method skill (S1-S3), on single-video
  questions and five-video \bench questions.}
  \label{fig:app_runtime}
\end{figure}

\cref{fig:app_runtime} breaks down the wall-clock time of \method on a
single A100 GPU, for 30 questions sampled across benchmarks. Building maps
takes 7.9\,s per video as deployed (3.0\,s for vehicle videos, which skip
pose and facing estimation), dominated by VGGT and by GroundingDINO with
SAM~2. Running every skill, a single-video question takes 6.0\,s instead of
0.9\,s for the base VLM with Qwen3-VL-8B, and a five-video \bench question
48\,s instead of 2.8\,s. Routing each question only to the skill it needs
reduces this to 3.2\,s and 34\,s. The base time is a single scoring forward
pass without generation, so these ratios are relative to a minimal VLM
call; the longer prompt itself adds only 0.02-0.13\,s. Maps are computed
once per video and reused across all questions about it. Loading all \method models
takes 36\,s once.

\subsubsection{Faster tool choices}
\label{app:sec17}
\begin{figure}[H]
  \centering
  \includegraphics[width=\textwidth]{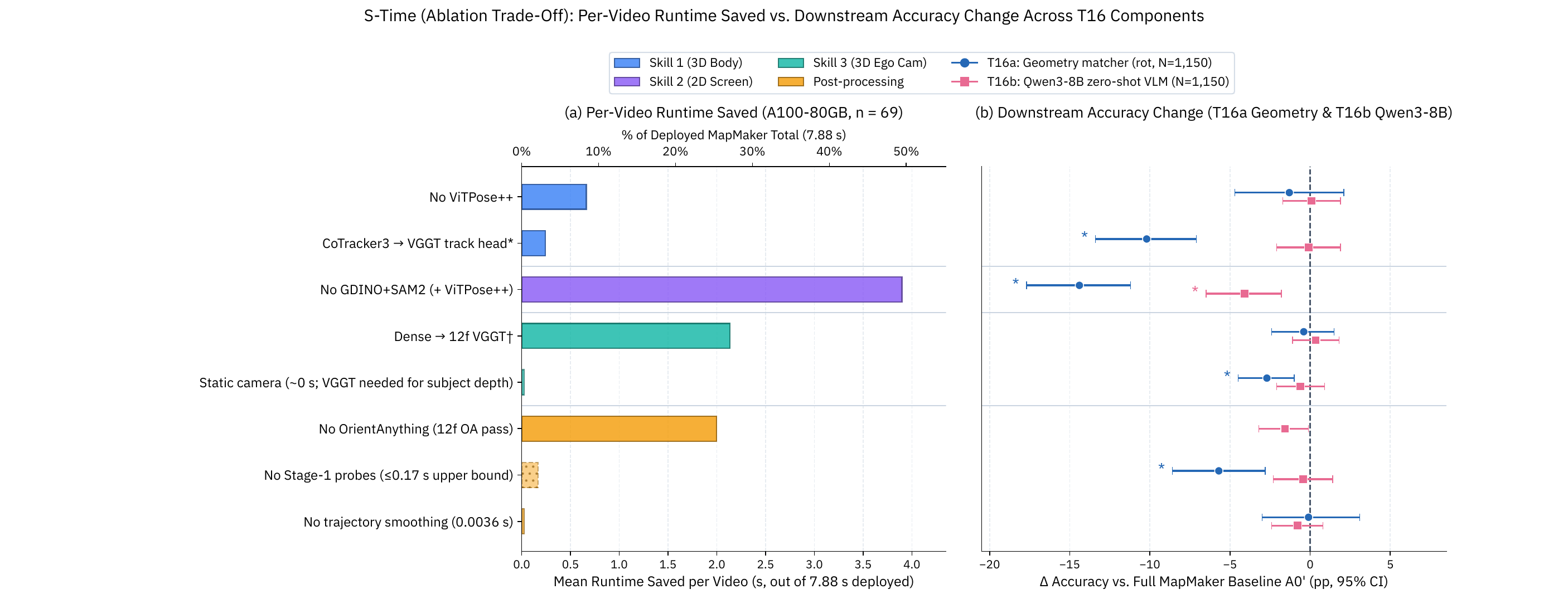}
  \caption{\textbf{Runtime saved \vs accuracy change} for faster tool
  choices: time saved per video (left) and change in accuracy for map-only
  matching and for Qwen3-VL-8B reading the maps (right; 95\% intervals).}
  \label{fig:app_runtime_tradeoff}
\end{figure}

\cref{fig:app_runtime_tradeoff} pairs the
time each faster variant saves with its effect on accuracy. Most savings
are not worth their cost: dropping GroundingDINO and SAM~2 saves 3.9\,s per
video but costs 14.4 points of map-only accuracy and 4.1 points for
Qwen3-VL-8B, and replacing CoTracker3 with VGGT's track head saves only
0.24\,s for a 10.2-point drop. Dropping Orient Anything saves 2.0\,s, but its
facing estimates are part of the map text the VLM reads. The one
worthwhile change is running VGGT on 12 frames instead of all frames, which
saves 2.1\,s per video (27\% of the total) with no measurable change in
accuracy.

\end{document}